\documentclass{article}

\PassOptionsToPackage{numbers, sort&compress}{natbib}
\usepackage[preprint]{neurips_2026}

\usepackage[utf8]{inputenc} % allow utf-8 input
\usepackage[T1]{fontenc}    % use 8-bit T1 fonts
\usepackage{hyperref}       % hyperlinks
\hypersetup{colorlinks=true, linkcolor=blue, citecolor=blue, urlcolor=teal}
\usepackage{url}            % simple URL typesetting
\usepackage{booktabs}       % professional-quality tables
\usepackage{amsmath}
\usepackage{amsfonts}
\usepackage{amssymb}% blackboard math symbols
\usepackage{nicefrac}       % compact symbols for 1/2, etc.
\usepackage{microtype}      % microtypography
\usepackage{xcolor}         % colors
\usepackage{graphicx}
\usepackage{subcaption}
\usepackage{wrapfig}
\usepackage{fontawesome5}
\usepackage{float}
\usepackage{tikz}
\usetikzlibrary{arrows.meta,calc,positioning}
\usepackage{placeins}
\input{Figures/waypoint_tikz_styles.tex}
\definecolor{owlteal}{RGB}{0,200,200}
\definecolor{owltealbg}{RGB}{0,45,55}
\definecolor{owlpurple}{RGB}{180,100,255}
\definecolor{owlpurplebg}{RGB}{50,20,90}

\title{Waypoint-2: A Separable Causal Video World Model for Real-Time Streaming on Consumer Devices}

\author{%
  \textbf{Jerry Xiong$^*$ \quad Rajit Rajpal$^*$ \quad Andrew Lapp$^*$ \quad Shahbuland Matiana$^*$ \quad Mithun Hunsur$^*$}  \\
  \textbf{Liew Wei Pyn$^*$ \quad Anmol Agarwal$^*$} \quad Ryan Craig \quad Scottie Fox \quad Chris Foster \\
  Elizabeth DaCruz \quad Carson Poole \quad Irene Park \quad David Rossi \quad Spencer Frazier \quad Louis Castricato \\[4pt]
  Overworld \\[2pt]
  {\small $^*$Equal contribution} \\[4pt]
  \href{https://over.world/waypoint-2}{\faGlobe~Project~Page} \\
}

\begin{document}

\maketitle

\begin{abstract}
We present \textbf{Waypoint-2}: a real-time interactive video world model trained on gameplay and egocentric real-world footage that generates 720p video on consumer GPUs from text, keyboard, and mouse input. Waypoint-2 uses Separable Causal Diffusion (SCD), which factorizes a causal video diffusion transformer (DiT) into an encoder and a lightweight decoder. The encoder summarizes the context once per frame, while the decoder attends only to the current frame and runs at every denoising step. This factorization places most of the model’s capacity in the encoder, whose computation is performed only once per frame. As a result, a larger model can fit within a fixed frame-rate budget. The factorization also supports a staged training procedure: We first pretrain the decoder on text-to-image (T2I) data, then train the encoder and decoder jointly on bidirectional video, before converting the model to causal generation. On an \textbf{RTX 5090}, Waypoint-2 generates 720p video at \textbf{75 FPS}, including decoding. Under the same benchmark, Waypoint-2 runs faster than Waypoint-1.5 on every GPU tested, despite having more parameters and generating higher-resolution video.
\end{abstract}

\begin{figure}[H]
    \centering
    \includegraphics[width=\linewidth]{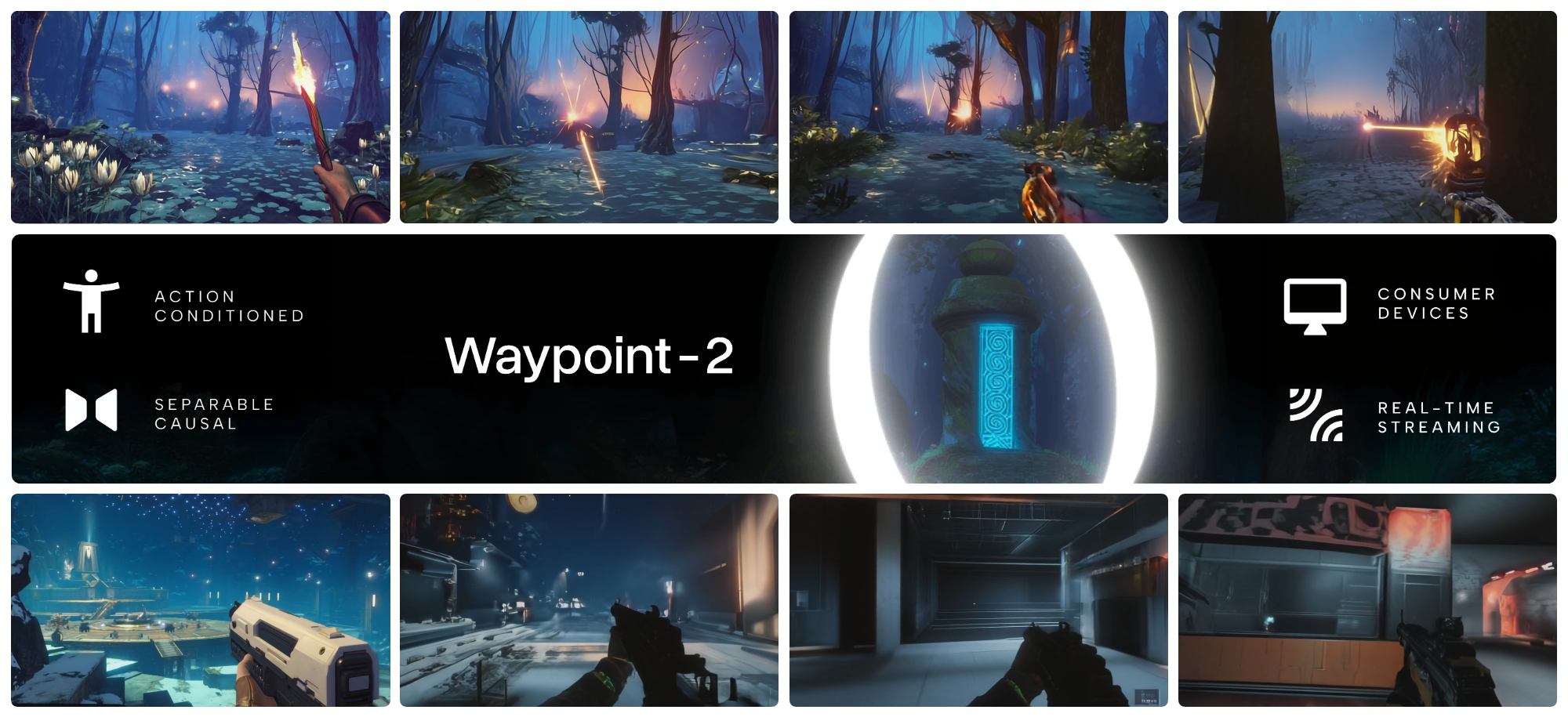}
    % \caption{\textbf{Waypoint-2 teaser.} Two example autoregressive rollouts generated in real time on a single consumer GPU (top and bottom rows). The 1.49B parameter model generates high-resolution video conditioned on text, keyboard and mouse input.}
    \caption{Waypoint-2 is a 1.49B parameter world model that generates autoregressive 720p video in real time on a single consumer GPU, supporting text, keyboard, and mouse inputs.}
    \label{fig:teaser}
\end{figure}

%======================================================================
\section{Introduction}\label{sec:introduction}

% World models generate sequences of observations conditional on actions.
% In interactive use, the model must respond to controller input in real-time for the entire session.
Video diffusion world models have demonstrated the capability to generate high-fidelity,
interactive, and explorable worlds \cite{genie3, hyworld2025,
li2025hunyuangamecraft, robbyantteam2026advancingopensourceworldmodels}, but
often rely on datacenter hardware to enable real-time interaction.
In Waypoint-1.5 \cite{rajpal2026waypoint15realtimevideoworld}, we demonstrated that a
1.28B-parameter world model can run in real time on consumer GPUs.
In this work, we introduce Waypoint-2, which builds on Waypoint-1.5 with
increased model capacity, higher generation fidelity, and support for text conditioning,
while further improving throughput on consumer hardware.
% This report aims to address the question: \textit{"How much model capacity
% can fit within a real-time budget on consumer hardware?"}

Waypoint-2 is based on the combination of several advancements in
model architecture and pretraining.
First, we develop a video autoencoder, described in Section~\ref{sec:autoencoder}, with a highly
compressed latent space, optimizing trade-offs between diffusability,
reconstruction fidelity, and latency.
Next, we introduce an improved diffusion architecture, detailed in
Section~\ref{sec:scd}, based on Separable Causal Diffusion
(SCD)~\cite{bai2026causality}.
SCD decouples context processing and denoising by separating the
model into two components: a temporally causal encoder that
summarizes past context, player inputs, and the text prompt into a unified
representation, and a diffusion decoder that denoises the next frame
conditional on the encoder's output. Compared to a typical diffusion model,
where the cost of each denoising pass scales with the total depth, the SCD
encoder's computational cost is incurred only once per frame, enabling greater
overall model capacity within the same inference-time latency
budget.\looseness-1

To leverage multimodal internet data, we introduce a multi-stage training
curriculum for Waypoint-2. First, due
to separability, we find that the decoder can be pretrained independently of the
encoder for text-to-image (T2I) generation, by replacing the encoder output with
a learnable beginning-of-sequence (BOS) embedding. This stage induces some
baseline capability in the decoder for denoising visual data, along with a
broader understanding of text and visual correspondences. Second, the encoder
and decoder are trained jointly for bidirectional text-to-video generation.
Third, the model is adapted for causal generation by introducing
framewise-causal masking to the encoder's attention. Fourth, the model is
finetuned for long-sequence generation with a rolling context window. The
resulting model is then distilled into a few-step generator, reducing inference
latency. Additional training details are described in
Section~\ref{sec:training}.

Many world models parameterize actions via camera pose
\cite{li2025hunyuangamecraft, zhu2026sanawm, xu2026wonder,
robbyantteam2026advancingopensourceworldmodels, team2026alayaworld}, which is
unable to represent actions that do not move the camera (e.g., interacting with
objects). Only a few models take raw input directly \cite{wang2026matrix,
mao2026yume1, robbyantteam2026advancingopensourceworldmodels, sun2025worldplay}.
By training on both real-world egocentric video data and gameplay footage,
Waypoint-2 enables real-time video generation conditional on text prompts as
well as low-level keyboard/mouse inputs.

Our contributions are summarized as follows:
\begin{itemize}
    \item We introduce Waypoint-2, a video world model that supports real-time
    720p generation, controllable via text and raw keyboard/mouse input.
    \item Waypoint-2 runs at 75 FPS on an RTX 5090, outperforming Waypoint-1.5
    in terms of inference throughput while demonstrating improved generation
    quality and controllability.
    \item We introduce the first high-resolution, interactive world model using separable causal diffusion, to our knowledge.
    \item We develop a multi-stage training curriculum that progresses from
    text-to-image pretraining of the decoder to bidirectional, causal, and
    long-context video training.
\end{itemize}

\vspace{-0.5cm}
\begin{table}[H]
\centering
\caption[Comparison with other world models]{Comparison with existing world
models. Reported FPS are based on varying hardware and settings.
Waypoint models are measured in BF16 end-to-end.
}
\label{tab:compare}
\small
\resizebox{\linewidth}{!}{%
\begin{tabular}{llllll}
\toprule
\textbf{Model} & \textbf{Resolution} & \textbf{Parameters} & \textbf{Action input} & \textbf{Hardware} & \textbf{Video FPS} \\
\midrule
HY-World 1.5 \cite{hyworld2025, sun2025worldplay} & 720p & 8.3B & keys, camera pose & 8 H800 & 24 \\
Hunyuan-GameCraft \cite{li2025hunyuangamecraft} & 720p & 13B & camera motion & not stated & 6.6 \\
LingBot-World-Fast \cite{robbyantteam2026advancingopensourceworldmodels} & 480p & 14B & keys, camera pose & 1 GPU node & 16 \\
Genie 3 \cite{genie3} & 720p & not disclosed & navigation, text & 8 H100 & 24 \\
Matrix-Game 3.0 \cite{wang2026matrix} & 720p & 5B & keyboard, mouse & 8 GPUs & 40 \\
Matrix-Game 3.5 \cite{qian2026matrix} & 704$\times$1280 & 5B & camera pose, text & 1 H100 & 20 \\
Waypoint-1.5 \cite{rajpal2026waypoint15realtimevideoworld} & 512$\times$1024 & 1.28B & keyboard, mouse & 1 RTX 5090 & 63 \\
Waypoint-2 (Ours) & 720p & 1.49B & keyboard, mouse, text & 1 RTX 5090 & 75 \\
\bottomrule
\end{tabular}}
\end{table}

%======================================================================
\section{Related Work}\label{sec:related}

World models originated in reinforcement learning as learned simulators in which
an agent can train its policy \cite{ha2018world}. Subsequently, diffusion models
enabled high-fidelity learned simulators for individual games
\cite{alonso2024diffusion, valevski2025diffusion,
rajpal2026decouplingappearancegeometrydiffusion}, which have since been extended
to open-ended worlds \cite{decart2024oasis, genie3, hyworld2025,
robbyantteam2026advancingopensourceworldmodels, zhu2026sanawm, dreamxworld2026},
physical AI \cite{cosmos3_2026, kairos2026}, and multiplayer environments and
agent-training settings \cite{savva2026solarisbuildingmultiplayervideo,
agarwal2026combat}. Many of these models take the user's input as camera motion
or pose \cite{li2025hunyuangamecraft, zhu2026sanawm, xu2026wonder,
robbyantteam2026advancingopensourceworldmodels, team2026alayaworld}. Matrix-Game
\cite{wang2026matrix}, Yume1.5 \cite{mao2026yume1}, LingBot-World (Act)
\cite{robbyantteam2026advancingopensourceworldmodels}, WorldPlay
\cite{sun2025worldplay} and Waypoint-1.5
\cite{rajpal2026waypoint15realtimevideoworld} instead condition on raw keyboard
and mouse input, and Waypoint-1.5 showed that such a model can run in real time
on consumer GPUs.

Initially, video diffusion models generated whole clips at once, with every frame attending to every other \cite{videoworldsimulators2024, hacohen2024ltx, wan2025wan}. However, interactive use requires generating one frame at a time in a streaming fashion. Self-Forcing \cite{huang2026self} and other works \cite{cui2026selfforcing, yang2025longlive} distill many-step bidirectional models into few-step causal models using distribution matching distillation (DMD) \cite{yin2024improved, yin2025slow}, and condition on their own rollouts during training to reduce autoregressive drift. These methods cut the number of denoising steps, but every step still runs the whole network over the frame and its context. Bai et al.~\cite{bai2026causality} found much of this work to be redundant: early layers compute nearly the same features at every step, and deep layers barely attend across frames. Their Separable Causal Diffusion (SCD) therefore runs a causal encoder once per frame and a lightweight decoder, which attends only within the frame, at every step. They demonstrated the method both by training on low-resolution video from scratch and by finetuning a T2V backbone. Waypoint-2 is, to our knowledge, the first interactive world model built on it.

%======================================================================
\section{Problem Formulation}
\label{sec:problem}

Let $x_1, \dots, x_T$ denote the latent frames from a video autoencoder
(Section~\ref{sec:autoencoder}). Each latent frame corresponds to $\tau=4$
consecutive video frames. Since the player's input is recorded at every video
frame, each latent frame $x_t$ is paired with $\tau$ actions $a_t =
(a_t^{\smash{(1)}}, \dots, a_t^{\smash{(\tau)}})$, each of which consists of a
binary mask for keys held, a vector in $\mathbb{R}^2$ for the mouse
displacement, and a scalar scroll-wheel input. A text prompt $c_t$
describes the scene and may vary over the course of a rollout. A world model
generates latent frames autoregressively, conditioning on all preceding frames,
actions, and prompts:
\begin{equation}
    p_\theta(x_{1:T} \mid a_{1:T}, c_{1:T}) = \prod_{t=1}^{T} p_\theta\!\left(x_t \mid x_{<t},\, a_{\le t},\, c_{\le t}\right).
    \label{eq:ar}
\end{equation}
We parameterize a generative model for the conditional distribution,
$p_\theta\!\left(x_t \mid x_{<t},\, a_{\le t},\, c_{\le t}\right)$,
via flow matching \cite{lipman2022flow}. Given a clean latent frame $x_t$ and a
noise level $\sigma \in [0, 1]$, a noisy latent frame is sampled by linearly
interpolating $x_t$ with Gaussian noise:
\begin{equation}
    x_t^{\sigma} = (1-\sigma)\, x_t + \sigma\, \varepsilon, \qquad \varepsilon \sim \mathcal{N}(0, I).
\end{equation}
A model, $v_\theta$, is trained to predict the velocity $\varepsilon - x_t$ from the noisy frame by minimizing a mean-squared-error (MSE) loss:
\begin{equation}
    \mathcal{L}_\text{flow} = \mathbb{E}_{t,\sigma,\varepsilon} \left[
        \left\| v_\theta\!\left(x_t^{\sigma}, \sigma, x_{<t}, a_{\le t}, c_{\le t} \right)
- \left(\varepsilon - x_t\right) \right\|^2
    \right].
    \label{eq:fm}
\end{equation}
During inference, we sample $x^{(1)}_t$ from the standard Gaussian distribution, and integrate the
velocity field
\begin{equation}
    \frac{dx_t^\sigma}{d\sigma} = v_\theta (x_t^\sigma, \sigma, x_{<t}, a_{\le t}, c_{\le t})
\end{equation}
from $\sigma = 1$ to $\sigma = 0$ to obtain the generated latent frame. In
practice, we approximate this integral via Euler's method, using $N$ iterative
sampling steps corresponding to $N$ distinct noise levels. After pretraining,
the accuracy of this approximation can be improved by distilling $v_\theta$
itself to approximate the integral of the learned velocity field
\cite{geng2026mean}, enabling accurate sampling with fewer steps and reduced
latency.\looseness-1

\section{Autoencoder}\label{sec:autoencoder}

\begin{figure}[!htbp]
    \centering
    \input{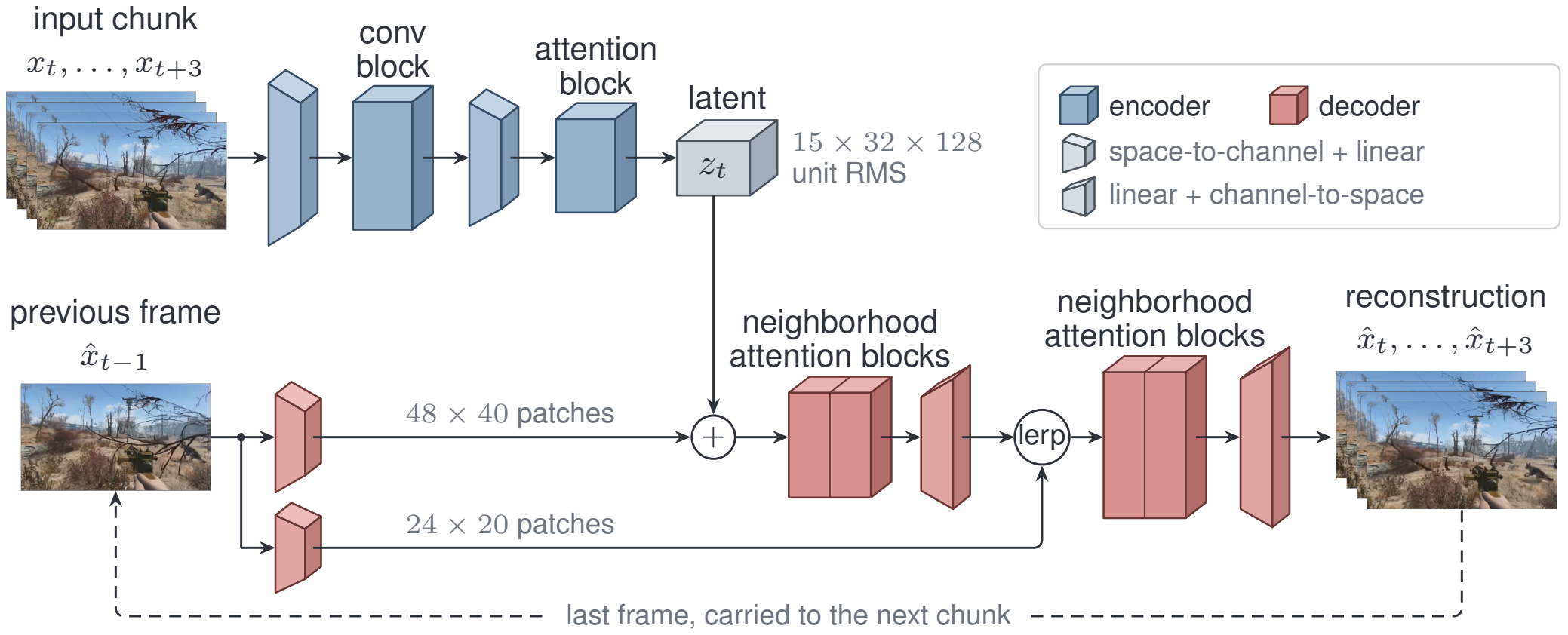}
    \caption[Autoencoder]{\textbf{Autoencoder architecture.} Each chunk of four
    frames is encoded independently into a $15 \times 32 \times 128$ latent with
    unit RMS along the channel dimension. The decoder reconstructs each chunk
    from the latent conditional on the final frame of the previous
    reconstruction. The encoder and decoder both consist of four hierarchical
    levels; for clarity, only two of the four levels are
    shown.}\label{fig:autoencoder}
\end{figure}

Waypoint-2 uses a custom causal video autoencoder with a highly compressed
latent space, designed to improve efficiency and diffusability. Each
chunk of 4 consecutive $720 \times 1280$ frames is encoded \emph{independently}
into a $15 \times 32$ grid of latent tokens with 128 channels each, giving an
overall compression ratio of $180\times$. We observe that latents
produced by existing chunk-causal encoders for video diffusion
exhibit high temporal redundancy across chunk boundaries, so removing temporal
processing from the encoder has little to no impact on reconstruction quality
while reducing wasted compute and simplifying the architecture. We note that
a latent space that genuinely compresses information across chunk boundaries may
demonstrate reduced diffusability compared to chunkwise-independent latents.
In particular, reducing the temporal redundancy of the latent space may increase
its intrinsic dimensionality and make it more difficult for the world model to
interpret previously generated context.\looseness-1

However, causal decoding can improve reconstruction quality regardless of whether the
encoder conditions on previous frames.
Since the encoding is lossy, the decoder must fill in high-frequency details
missing from the latent with plausible generations. Having the decoder
condition on its own previous reconstructions enables it to generate
high-frequency details that are consistent across time.
Existing video autoencoders commonly use causal convolutions to condition on
previous latents, rather than previous reconstructions. This approach
has relatively limited expressivity, but can be parallelized across time.
However, for our application of streaming interactive inference, this
parallelizability provides no benefit. So, our decoder conditions on the final
frame of the previous reconstruction, looping its last output back to the input
during both training and inference.

The decoder is trained with a combination of a smoothed $L_1$ pixel loss and a
perceptual feature-matching loss. Both terms use the $p$-norm \[d(\hat{x}, x) =
\frac{\|\hat{x} - x\|_2^2}{\text{sg}\{ (\|\hat{x} - x\|_2^2 + \epsilon)^{p}
\}},\]
where $\text{sg}$ denotes the stop-gradient operator, and we use $\epsilon = 10^{-3}$ and
$p = 0.5$. The overall autoencoder training loss is given by
\[\mathcal{L}_{\text{AE}} = d(\hat{x}, x) + \lambda_{\text{perceptual}}\,
d(\phi(\hat{x}), \phi(x)).\]
Here, \(x\) denotes the original frame, \(\hat{x}\) its reconstruction, and
\(\phi\) a perceptual feature extractor (where we use DINOv2 ViT-B/14
\cite{oquab2023dinov2}). The coefficient \(\lambda_{\text{perceptual}}=0.2\)
controls the weight of the perceptual loss relative to the reconstruction loss.

The architecture of our autoencoder is loosely based on HDiT
\cite{crowson2024scalable}, and consists of a series of
hierarchical blocks with downsampling and upsampling layers between
adjacent levels of the encoder and decoder, respectively.
Each block contains pre-norm residual sub-blocks, including a spatial
mixing layer (either convolutional or attention-based) and an MLP.
Instead of skip connections, each decoder level blends its hidden state with an
embedding of the corresponding patch from the previous reconstructed frame.
Latents are normalized to unit RMS along the channel dimension during both
training and inference. During encoder training, the latents are corrupted with
Gaussian noise at a randomly sampled noise level. In a separate finetuning
phase, the encoder is frozen, latent noising is disabled, and only the
autoregressive decoder is trained to maximize reconstruction fidelity.

The autoencoder architecture is summarized in Figure~\ref{fig:autoencoder}, and
evaluation metrics for reconstruction quality are provided in
Table~\ref{tab:ae}. We compare the Waypoint-2 autoencoder with TAEHV
\cite{BoerBohan2025TAEHV}, the autoencoder used in Waypoint-1.5. Qualitative
examples are provided in Appendix~\ref{app:ae_samples}.

\begin{table}[ht]
\centering
\caption[Autoencoder reconstruction quality]{Reconstruction quality on 5000
held-out video clips ($720 \times 1280$ resolution, 33 frames each).
Waypoint-1.5 downsampled videos to $512\times 1024$ before encoding them
with TAEHV, then resized outputs back to 720p. The Waypoint-2 autoencoder
natively encodes 720p inputs with a higher compression ratio, resulting in
approximately the same latent dimensionality.
FVD \cite{unterthiner2018towards}
is evaluated by dividing each reconstruction into two clips of 16 frames each,
resulting in 10K total samples.\looseness-1}\label{tab:ae}
\vspace{0.1cm}
\small
\begin{tabular}{lcccccc}
\toprule
\textbf{Autoencoder} & \textbf{Resolution} & 
\textbf{Compression} & \textbf{PSNR} $\uparrow$ & \textbf{SSIM} $\uparrow$ & \textbf{LPIPS} $\downarrow$ & \textbf{FVD} $\downarrow$ \\
\midrule
TAEHV \cite{BoerBohan2025TAEHV} & $512 \times 1024$ & 96$\times$ &
31.01 & 0.8956 & 0.1058 & 16.95 \\
Waypoint-2 AE & $720 \times 1280$ & 180$\times$ &
\textbf{34.70} & \textbf{0.9354} & \textbf{0.1005} & \textbf{4.530} \\
\bottomrule
\end{tabular}
\end{table}

%======================================================================
\section{World Model Architecture}

\paragraph{Separable Causal Diffusion}\label{sec:scd}

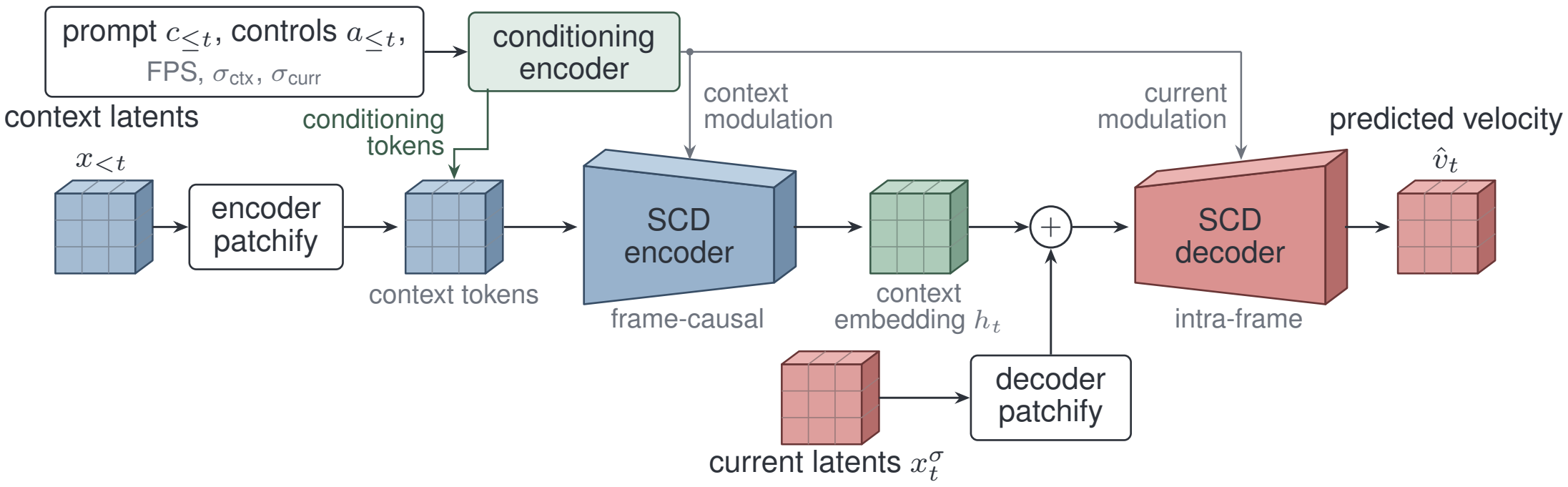
\begin{figure}[H]
    \centering
    \begin{tikzpicture}[wpFig]
  % =========================================================================
  % TOP RAIL (y = 1.62): CONDITIONING BOX -> ARROW RIGHT -> CONDITIONING ENCODER
  % =========================================================================
  \node[flatBox, anchor=west, inner xsep=4.5pt, inner ysep=3.2pt] (cond_in) at (0.05, 1.62)
    {prompt $c_{\le t}$, controls $a_{\le t}$,\\[1pt]
     {\scriptsize\color{wpMuted}FPS, $\sigma_{\text{ctx}}$, $\sigma_{\text{curr}}$}};

  \node[cndFlat, minimum width=1.95cm, minimum height=0.68cm] (cond_enc) at (4.95, 1.62)
    {conditioning\\[-1pt]encoder};
  \draw[wpFlow] (cond_in.east) -- (cond_enc.west);

  % =========================================================================
  % MAIN SPINE (y = 0): CONTEXT LATENTS -> SCD ENCODER -> (+) -> SCD DECODER
  % =========================================================================
  \wpTokSlab{0.52}{0}{0.74}{0.16}{0.12}{enc}
  \node[lbl, anchor=south] at (0.58, 0.50) {context latents\\[1pt]$x_{<t}$};

  \node[flatBox, minimum width=1.42cm, minimum height=0.58cm] (enc_p) at (2.10, 0)
    {encoder\\[-1pt]patchify};

  \wpTokSlab{3.76}{0}{0.74}{0.16}{0.12}{enc}
  \node[sub, anchor=north] at (3.84, -0.52) {context tokens};

  \wpCodec{5.92}{0}{1.76}{1.28}{0.88}{0.20}{0.15}{enc}{SCD\\[-1pt]encoder}
  \node[sub, anchor=north] at (6.00, -0.74) {frame-causal};

  \wpTokSlab{8.06}{0}{0.74}{0.16}{0.12}{cnd}
  \node[sub, anchor=north] at (8.14, -0.52) {context\\[-1pt]embedding $h_t$};

  \node[wpOp] (sum) at (9.36, 0) {$+$};

  \wpCodec{11.02}{0}{1.76}{0.88}{1.28}{0.20}{0.15}{dec}{SCD\\[-1pt]decoder}
  \node[sub, anchor=north] at (11.10, -0.74) {intra-frame};

  \wpTokSlab{12.94}{0}{0.74}{0.16}{0.12}{dec}
  \node[lbl, anchor=south] at (13.02, 0.50) {predicted velocity\\[1pt]$\hat{v}_t$};

  % =========================================================================
  % LOCAL CURRENT-LATENT BRANCH (Introduced right under the + operator)
  % =========================================================================
  \wpTokSlab{7.24}{-1.58}{0.74}{0.16}{0.12}{dec}
  \node[lbl, anchor=north] at (7.30, -2.06) {current latents $x_t^\sigma$};

  \node[flatBox, minimum width=1.48cm, minimum height=0.58cm] (dec_p) at (9.36, -1.58)
    {decoder\\[-1pt]patchify};

  \draw[wpFlow] (7.77, -1.58) -- (dec_p.west);
  \draw[wpFlow] (dec_p.north) -- (sum.south);

  % =========================================================================
  % DATA FLOW & MODULATION WIRES
  % =========================================================================
  \draw[wpFlow] (1.05, 0) -- (enc_p.west);
  \draw[wpFlow] (enc_p.east) -- (3.32, 0);
  \draw[wpFlow] (4.30, 0) -- (4.98, 0);
  \draw[wpFlow] (6.98, 0) -- (7.62, 0);
  \draw[wpFlow] (8.60, 0) -- (sum.west);
  \draw[wpFlow] (sum.east) -- (10.08, 0);
  \draw[wpFlow] (12.08, 0) -- (12.50, 0);

  \draw[->, draw=cndL, line width=0.52pt] (4.15, 1.28) -- (4.15, 0.72) -| (3.84, 0.44);
  \node[sub, text=cndL, align=right, anchor=east] at (3.76, 0.88) {conditioning\\[-1pt]tokens};

  \draw[modWire] (cond_enc.east) -- (11.12, 1.62);
  \wpModDot{6.02}{1.62}
  \draw[modFlow] (6.02, 1.62) -- (6.02, 0.62);
  \draw[modFlow] (11.12, 1.62) -- (11.12, 0.62);
  \node[sub, align=left, anchor=west] at (6.14, 1.12) {context\\[-1pt]modulation};
  \node[sub, align=right, anchor=east] at (11.00, 1.12) {current\\[-1pt]modulation};
\end{tikzpicture}
    \caption[Waypoint-2 architecture]{\textbf{Waypoint-2 architecture.} The conditioning encoder turns the prompt, controls, frame rate and noise levels into conditioning tokens and modulation vectors. The SCD Encoder processes past latents and their conditioning tokens once per frame using frame-causal attention and a KV-cache. Its context embedding is combined with the noisy latent embedding of the current frame. The SCD decoder then predicts the velocity at each denoising step, attending only within the current frame.}
    \label{fig:architecture}
\end{figure}

SCD \cite{bai2026causality} factorizes the velocity network $v_\theta$, trained
with the objective in Equation~\eqref{eq:fm}, into an encoder $E$ that
propagates information across time and a decoder $D$ that performs denoising
(Figure~\ref{fig:architecture}).
\begin{equation}
    h_t = E\!\left(x_{<t},\, a_{\le t},\, c_{\le t}\right), \qquad \hat{v}_t = D\!\left(x_t^{\sigma},\, \sigma,\, h_t\right).
    \label{eq:scd}
\end{equation}
The encoder runs once per latent frame, mapping the history of previous latents
and actions to a context embedding $h_t$. The decoder then denoises frame $t$
conditioned on $h_t$, attending only within that frame, and is
evaluated at every denoising step. Unlike the original SCD formulation, which
trains the encoder causally, we first train the encoder with bidirectional
attention and then finetune it for causal generation
(Section~\ref{sec:training}).

\paragraph{Encoder Architecture}
The encoder produces an embedding of the preceding context, which is then passed
to the decoder to generate the next frame. Specifically, input tokens
corresponding to frame $t-1$ are mapped to a context embedding used to denoise frame $t$,
with a learned BOS input embedding for the first timestep. Each token always
attends to all tokens in the same frame, while attention across frames depends
on the current stage of the training curriculum  (Section~\ref{sec:training}).
In Stage II, the encoder processes noisy versions of all frames using
bidirectional attention. In Stage III, attention is causally masked, and the
encoder receives clean past frames as input. In Stage IV, its attention is
further restricted to a rolling window of recent frames and a small set of
pinned frames retained from the beginning of the rollout.
The encoder's output embeddings are normalized and passed to the decoder through
two linear projections, one for the spatial tokens and one for the conditioning
tokens.

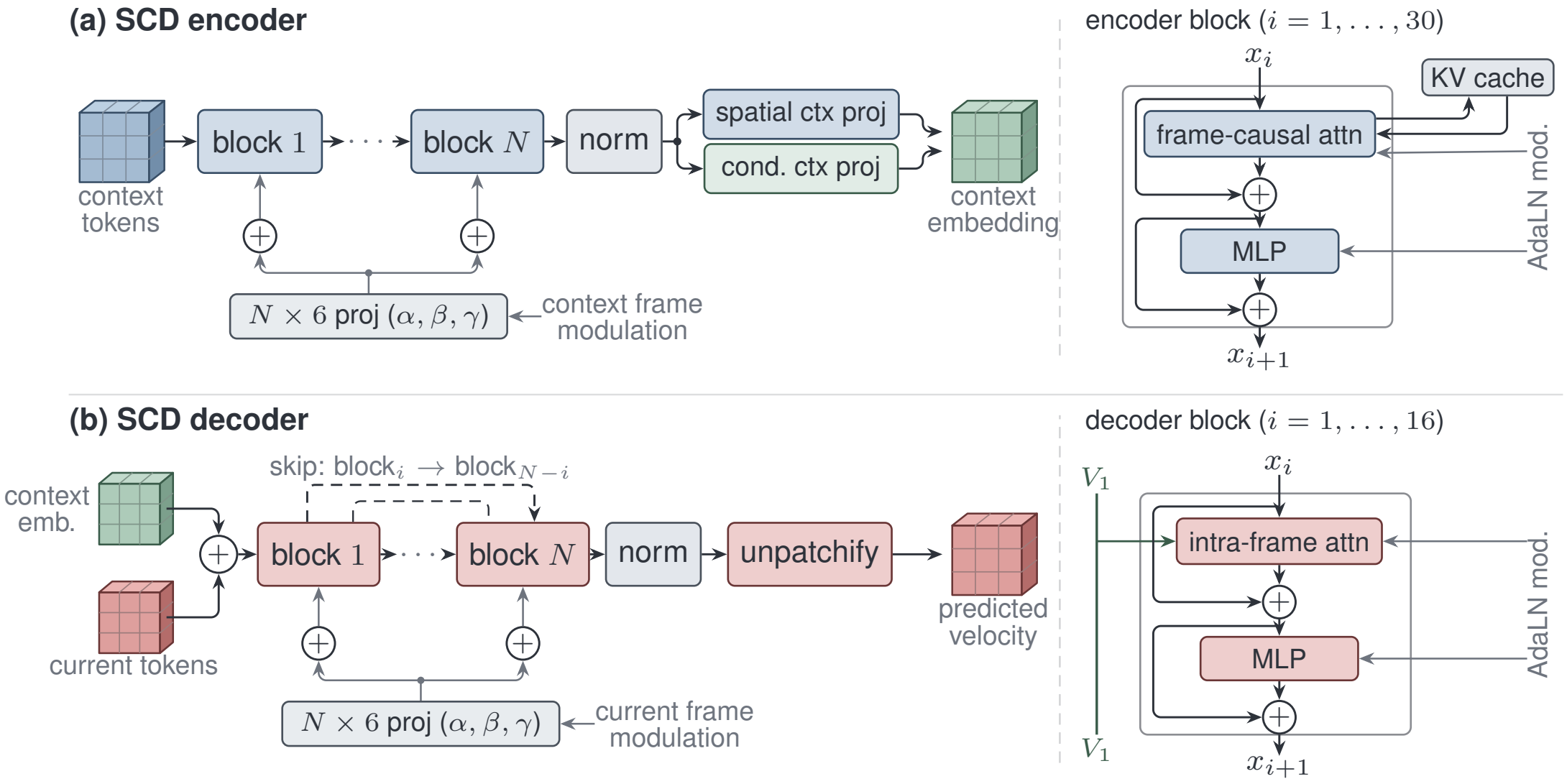
\begin{figure}[H]
    \centering
    \begin{tikzpicture}[wpFig]
  % =========================================================================
  % (a) SCD ENCODER (Top Half)
  % =========================================================================
  \begin{scope}[yshift=0cm]
    \node[lbl, anchor=west, font=\sffamily\footnotesize\bfseries] at (0.0, 1.15) {(a) SCD encoder};
    \node[sub, anchor=west, text=wpInk] at (9.35, 1.15) {encoder block ($i = 1, \dots, 30$)};

    % Main horizontal stream
    \wpTokSlab{0.42}{0.05}{0.64}{0.14}{0.11}{enc}
    \node[sub, anchor=north] at (0.48, -0.36) {context\\[-1pt]tokens};

    \node[flatBox, fill=encF!45!white, draw=encL, minimum width=1.14cm, minimum height=0.58cm]
      (eb1) at (1.76, 0.05) {block $1$};
    \node[lbl, text=wpMuted] at (2.76, 0.05) {$\dots$};
    \node[flatBox, fill=encF!45!white, draw=encL, minimum width=1.14cm, minimum height=0.58cm]
      (ebn) at (3.76, 0.05) {block $N$};
    \node[flatBox, fill=latF!55!white, draw=latL, minimum width=0.86cm, minimum height=0.58cm]
      (enorm) at (5.02, 0.05) {norm};

    \node[flatBox, fill=encF!45!white, draw=encL, minimum width=1.78cm, minimum height=0.38cm,
      font=\sffamily\scriptsize] (esproj) at (6.74, 0.30) {spatial ctx proj};
    \node[cndFlat, minimum width=1.78cm, minimum height=0.38cm,
      font=\sffamily\scriptsize] (ecproj) at (6.74, -0.20) {cond.\ ctx proj};

    \wpTokSlab{8.45}{0.05}{0.64}{0.14}{0.11}{cnd}
    \node[sub, anchor=north] at (8.51, -0.36) {context\\[-1pt]embedding};

    \draw[wpFlow] (0.88, 0.05) -- (eb1.west);
    \draw[wpFlow] (eb1.east) -- (2.54, 0.05);
    \draw[wpFlow] (2.98, 0.05) -- (ebn.west);
    \draw[wpFlow] (ebn.east) -- (enorm.west);

    \wpDot{5.60}{0.05}
    \draw[wpWire] (enorm.east) -- (5.60, 0.05);
    \draw[wpFlow] (5.60, 0.05) |- (esproj.west);
    \draw[wpFlow] (5.60, 0.05) |- (ecproj.west);
    \draw[wpFlow] (esproj.east) -- (7.86, 0.30) |- (8.04, 0.14);
    \draw[wpFlow] (ecproj.east) -- (7.86, -0.20) |- (8.04, -0.04);

    % Shared modulation rail (clean split into block 1 and block N)
    \node[wpOp, minimum size=0.30cm] (em1) at (1.76, -0.82) {$+$};
    \node[wpOp, minimum size=0.30cm] (emn) at (3.76, -0.82) {$+$};
    \node[flatBox, fill=latF!45!white, draw=latL, font=\sffamily\scriptsize,
      inner sep=2.5pt, minimum width=2.55cm] (eproj) at (2.76, -1.56) {$N \times 6$ proj ($\alpha,\beta,\gamma$)};

    \draw[modFlow] (em1.north) -- (eb1.south);
    \draw[modFlow] (emn.north) -- (ebn.south);
    \draw[modWire] (eproj.north) -- (2.76, -1.16);
    \wpModDot{2.76}{-1.16}
    \draw[modFlow] (2.76, -1.16) -| (em1.south);
    \draw[modFlow] (2.76, -1.16) -| (emn.south);

    \node[sub, anchor=west] (ecmod) at (4.35, -1.56) {context frame\\[-1pt]modulation};
    \draw[modFlow] (ecmod.west) -- (eproj.east);

    % Subtle vertical divider
    \draw[draw=wpInk!22, densely dashed, line width=0.45pt] (9.12, -1.92) -- (9.12, 1.22);

    % Right detail: Encoder block
    \draw[draw=wpInk!55, line width=0.5pt, rounded corners=2pt] (9.70, -1.66) rectangle (12.18, 0.56);
    \node[lbl] (exi) at (10.96, 0.82) {$x_i$};
    \node[flatBox, fill=encF!45!white, draw=encL, minimum width=1.80cm, minimum height=0.42cm,
      font=\sffamily\scriptsize] (eattn) at (10.96, 0.12) {frame-causal attn};
    \node[wpOp, minimum size=0.30cm] (er1) at (10.96, -0.44) {$+$};
    \node[flatBox, fill=encF!45!white, draw=encL, minimum width=1.45cm, minimum height=0.38cm,
      font=\sffamily\scriptsize] (emlp) at (10.96, -0.96) {MLP};
    \node[wpOp, minimum size=0.30cm] (er2) at (10.96, -1.50) {$+$};
    \node[lbl] (exout) at (10.96, -1.96) {$x_{i+1}$};

    \node[flatBox, fill=latF!55!white, draw=latL, font=\sffamily\scriptsize, inner sep=2.2pt]
      (ekv) at (13.06, 0.64) {KV cache};
    \node[sub, rotate=90] (eadaln) at (13.52, -0.46) {AdaLN mod.};

    % Main vertical flow + residual bypasses branching cleanly above arrowheads
    \draw[wpWire] (exi.south) -- (10.96, 0.44);
    \draw[wpFlow] (10.96, 0.44) -- (eattn.north);
    \draw[wpFlow] (10.96, 0.44) -- (9.82, 0.44) |- (er1.west);

    \draw[wpFlow] (eattn.south) -- (er1.north);

    \draw[wpWire] (er1.south) -- (10.96, -0.66);
    \draw[wpFlow] (10.96, -0.66) -- (emlp.north);
    \draw[wpFlow] (10.96, -0.66) -- (9.82, -0.66) |- (er2.west);

    \draw[wpFlow] (emlp.south) -- (er2.north);
    \draw[wpFlow] (er2.south) -- (exout.north);

    % KV cache read/write
    \draw[wpFlow] ([yshift=4pt]eattn.east) -| ([xshift=-5pt]ekv.south);
    \draw[wpFlow] ([xshift=5pt]ekv.south) |- ([yshift=0pt]eattn.east);

    % Two separate horizontal arrows from AdaLN mod. text
    \draw[modFlow] (13.42, -0.04) -- ([yshift=-5pt]eattn.east);
    \draw[modFlow] (13.42, -0.96) -- (emlp.east);
  \end{scope}

  % Horizontal separator between (a) and (b)
  \draw[draw=wpInk!16, line width=0.45pt] (0.0, -2.28) -- (13.75, -2.28);

  % =========================================================================
  % (b) SCD DECODER (Bottom Half)
  % =========================================================================
  \begin{scope}[yshift=-3.75cm]
    \node[lbl, anchor=west, font=\sffamily\footnotesize\bfseries] at (0.0, 1.22) {(b) SCD decoder};
    \node[sub, anchor=west, text=wpInk] at (9.35, 1.22) {decoder block ($i = 1, \dots, 16$)};

    \wpTokSlab{0.56}{0.42}{0.56}{0.12}{0.10}{cnd}
    \node[sub, anchor=east] at (0.20, 0.42) {context\\[-1pt]emb.};

    \wpTokSlab{0.56}{-0.58}{0.56}{0.12}{0.10}{dec}
    \node[sub, anchor=north] at (0.60, -0.92) {current tokens};

    \node[wpOp, minimum size=0.34cm] (din) at (1.38, 0.0) {$+$};
    \draw[wpFlow] (0.90, 0.42) -| (din.north);
    \draw[wpFlow] (0.90, -0.58) -| (din.south);

    \node[flatBox, fill=decF!45!white, draw=decL, minimum width=1.12cm, minimum height=0.58cm]
      (db1) at (2.30, 0.0) {block $1$};
    \node[lbl, text=wpMuted] at (3.24, 0.0) {$\dots$};
    \node[flatBox, fill=decF!45!white, draw=decL, minimum width=1.12cm, minimum height=0.58cm]
      (dbn) at (4.18, 0.0) {block $N$};
    \node[flatBox, fill=latF!55!white, draw=latL, minimum width=0.84cm, minimum height=0.58cm]
      (dnorm) at (5.38, 0.0) {norm};
    \node[flatBox, fill=decF!45!white, draw=decL, minimum width=1.34cm, minimum height=0.58cm]
      (dunp) at (6.82, 0.0) {unpatchify};

    \wpTokSlab{8.45}{0.0}{0.64}{0.14}{0.11}{dec}
    \node[sub, anchor=north] at (8.51, -0.40) {predicted\\[-1pt]velocity};

    \draw[wpFlow] (din.east) -- (db1.west);
    \draw[wpFlow] (db1.east) -- (3.02, 0.0);
    \draw[wpFlow] (3.46, 0.0) -- (dbn.west);
    \draw[wpFlow] (dbn.east) -- (dnorm.west);
    \draw[wpFlow] (dnorm.east) -- (dunp.west);
    \draw[wpFlow] (dunp.east) -- (8.04, 0.0);

    % U-Net skip connections
    \draw[wpFlowDash] ([xshift=-3pt]db1.north) -- ++(0, 0.34) -| ([xshift=3pt]dbn.north);
    \draw[wpWire, densely dashed, line width=0.45pt]
      ([xshift=9pt]db1.north) -- ++(0, 0.19) -| ([xshift=-9pt]dbn.north);
    \node[sub, anchor=south] at (3.24, 0.66) {skip: $\text{block}_i \to \text{block}_{N-i}$};

    % Shared modulation rail (clean split into block 1 and block N)
    \node[wpOp, minimum size=0.30cm] (dm1) at (2.30, -0.82) {$+$};
    \node[wpOp, minimum size=0.30cm] (dmn) at (4.18, -0.82) {$+$};
    \node[flatBox, fill=latF!45!white, draw=latL, font=\sffamily\scriptsize,
      inner sep=2.5pt, minimum width=2.55cm] (dproj) at (3.24, -1.56) {$N \times 6$ proj ($\alpha,\beta,\gamma$)};

    \draw[modFlow] (dm1.north) -- (db1.south);
    \draw[modFlow] (dmn.north) -- (dbn.south);
    \draw[modWire] (dproj.north) -- (3.24, -1.16);
    \wpModDot{3.24}{-1.16}
    \draw[modFlow] (3.24, -1.16) -| (dm1.south);
    \draw[modFlow] (3.24, -1.16) -| (dmn.south);

    \node[sub, anchor=west] (dcmod) at (4.84, -1.56) {current frame\\[-1pt]modulation};
    \draw[modFlow] (dcmod.west) -- (dproj.east);

    % Subtle vertical divider
    \draw[draw=wpInk!22, densely dashed, line width=0.45pt] (9.12, -1.92) -- (9.12, 1.28);

    % Right detail: Decoder block + V_1 incoming residual
    \draw[draw=wpInk!55, line width=0.5pt, rounded corners=2pt] (9.86, -1.66) rectangle (12.35, 0.56);
    \node[lbl] (dxi) at (11.14, 0.82) {$x_i$};
    \node[flatBox, fill=decF!45!white, draw=decL, minimum width=1.82cm, minimum height=0.42cm,
      font=\sffamily\scriptsize] (dattn) at (11.14, 0.12) {intra-frame attn};
    \node[wpOp, minimum size=0.30cm] (dr1) at (11.14, -0.44) {$+$};
    \node[flatBox, fill=decF!45!white, draw=decL, minimum width=1.45cm, minimum height=0.38cm,
      font=\sffamily\scriptsize] (dmlp) at (11.14, -0.96) {MLP};
    \node[wpOp, minimum size=0.30cm] (dr2) at (11.14, -1.50) {$+$};
    \node[lbl] (dxout) at (11.14, -1.96) {$x_{i+1}$};

    % V_1 value residual mixed into attention
    \draw[cndL, line width=0.65pt] (9.46, 0.56) -- (9.46, -1.66);
    \node[sub, text=cndL, anchor=south] at (9.46, 0.59) {$V_1$};
    \node[sub, text=cndL, anchor=north] at (9.46, -1.69) {$V_1$};
    \draw[->, draw=cndL, line width=0.52pt] (9.46, 0.12) -- (dattn.west);

    \node[sub, rotate=90] (dadaln) at (13.52, -0.46) {AdaLN mod.};

    % Main vertical flow + residual bypasses branching cleanly above arrowheads
    \draw[wpWire] (dxi.south) -- (11.14, 0.44);
    \draw[wpFlow] (11.14, 0.44) -- (dattn.north);
    \draw[wpFlow] (11.14, 0.44) -- (9.98, 0.44) |- (dr1.west);

    \draw[wpFlow] (dattn.south) -- (dr1.north);

    \draw[wpWire] (dr1.south) -- (11.14, -0.66);
    \draw[wpFlow] (11.14, -0.66) -- (dmlp.north);
    \draw[wpFlow] (11.14, -0.66) -- (9.98, -0.66) |- (dr2.west);

    \draw[wpFlow] (dmlp.south) -- (dr2.north);
    \draw[wpFlow] (dr2.south) -- (dxout.north);

    % Two separate horizontal arrows from AdaLN mod. text
    \draw[modFlow] (13.42, 0.12) -- (dattn.east);
    \draw[modFlow] (13.42, -0.96) -- (dmlp.east);
  \end{scope}
\end{tikzpicture}
    \caption[SCD encoder and decoder]{\textbf{SCD encoder and decoder.} (a) The
    encoder processes context tokens using frame-causal attention, caches the
    resulting keys and values, and projects its normalized output to produce a
    context embedding. (b) The decoder adds the context embedding to the
    embedding of the noised latents of the current frame and predicts the
    velocity, with intra-frame attention, skip connections, and value
    residuals.\looseness-1}
    \label{fig:encdec}
\end{figure}

\paragraph{Decoder Architecture}
The decoder generates the next frame by combining its context embedding with the
noised latent and the frame’s conditioning tokens (Figure~\ref{fig:encdec}).
The embedding of the noised latent tokens is added to the context embedding
and processed via strictly intra-frame attention.
The decoder's 16 layers are joined by 8 U-Net style skip connections, and
value residuals from the first attention layer are mixed into later layers
with learned per-layer weights \cite{zhou2025value}. The decoder is modulated by
the noise level via AdaLN and outputs a velocity prediction, optimizing the flow
matching loss specified in Equation~\eqref{eq:fm}.

\paragraph{Conditioning}

Waypoint-2 is conditioned on the following signals:
\begin{itemize}
    \item \textbf{Text.} Qwen 3.5 encodes the prompt, and a small transformer with learned register tokens condenses its hidden states into a fixed set of text tokens and a global vector.
    \item \textbf{Controls.} The model uses one control token per video frame, derived from the held keys, mouse displacement, and scroll direction.
    \item \textbf{Frame rate.} The model receives an embedding of the source frame rate, allowing it to train on clips recorded at different rates.
    \item \textbf{Noise level.} The noise level of the frame being denoised modulates the decoder, and the noise level of the context frames modulates the encoder.
\end{itemize}

% \begin{figure}[h!]
%     \centering
%     \input{Figures/fig5_conditioning.tex}
%     \caption[Conditioning encoder]{\textbf{Conditioning encoder.} The prompt and
%     control embeddings form the conditioning tokens of each frame, which are
%     added to the embeddings of the frame rate and noise level.}
%     \label{fig:conditioning}
% \end{figure}

\paragraph{BOS embeddings}
The first frame of a rollout has no preceding frame for the encoder to read. This slot is therefore filled with a learned BOS embedding, which is also added to every other encoder input. This design allows for text-to-image (T2I) generation in the absence of preceding video context. Because T2I generation and video generation share the same parameters, the decoder can be pretrained independently (Section~\ref{sec:training}).

\paragraph{Cost Analysis}
At inference, each latent frame requires one encoder pass over the newest frame, $N$ decoder passes and one autoencoder decode. The encoder pass also appends the frame's keys and values to the cache. Excluding the autoencoder, the cost of a latent frame is therefore $C_{\text{SCD}} = C_E + N\, C_D$, where $C_E$ and $C_D$ denote the costs of one encoder pass and one decoder pass. Conversely, a single-stream model, such as Waypoint-1.5 runs every layer with full-context attention at every denoising step, incurring its entire cost $N$ times per frame. 

Table~\ref{tab:flops} quantifies this difference for the configuration in Table~\ref{tab:model_config} with a full cache. An encoder pass costs 4.08 TFLOPs, 80\% of which is attention over the cached context, while a decoder step costs only 0.49 TFLOPs. With the four denoising steps used at inference, a latent frame therefore costs 6.0 TFLOPs. Running the same 46 layers as a single stream would cost 25.2 TFLOPs, or 4.2 times as much. A single-stream model with equivalent capacity, layer dimensions, and per-frame cost to Waypoint-2 would support only 11 layers at a higher per-frame latency. 

\begin{table}[!htbp]
\centering
\caption[Forward cost per latent frame]{Forward cost per latent frame in TFLOPs, at steady state with a full context of 64 frames plus 4 pinned frames. We count the matrix multiplications in the transformer layers. The single-stream model has the same 46 layers but runs all of them at every step, each attending to the full context.}
\label{tab:flops}
\small
\setlength{\tabcolsep}{4pt}
\begin{tabular*}{\linewidth}{@{\extracolsep{\fill}}lcccccc@{}}
\toprule
 & $N = 1$ & $N = 2$ & $N = 4$ & $N = 8$ & $N = 16$ & $N = 48$ \\
\midrule
SCD (encoder once, decoder $N$ times) & 4.57 & 5.06 & 6.04 & 8.00 & 11.92 & 27.58 \\
Single stream, same layers & 6.30 & 12.60 & 25.20 & 50.39 & 100.79 & 302.36 \\
Ratio & 1.4$\times$ & 2.5$\times$ & 4.2$\times$ & 6.3$\times$ & 8.5$\times$ & 11.0$\times$ \\
Single-stream depth at equal cost & 34 & 19 & 11 & 7 & 5 & 4 \\
\bottomrule
\end{tabular*}
\end{table}

This cost decomposition favors placing more layers in the encoder while keeping
the decoder as shallow as quality permits. In Waypoint-2, the encoder accounts
for 52\% of the model’s parameters, while the decoder accounts for 30\%, and the
rest for the autoencoder. Only the decoder runs at every denoising step while
the encoder is only run once per generated frame. The same asymmetry helps
during training, where one encoder pass can serve several decoder noise draws
(Section~\ref{sec:training}). The number of tokens per frame, set by the
autoencoder (Section~\ref{sec:autoencoder}), scales both terms. Measurements on
real GPUs (Figure~\ref{fig:cost}) broadly agree with the FLOP estimates in
Table~\ref{tab:flops}. The encoder accounts for 63–66\% of the latency per
latent frame, close to its 68\% share of the FLOPs. The four decoder steps
account for about 25\% of the latency, and autoencoder decoding accounts for the
remaining 10\%.

\begin{table}[!htbp]
\centering
\caption[Waypoint-2 model configuration]{Waypoint-2 model configuration.}
\label{tab:model_config}
\small
\begin{tabular}{ll}
\toprule
\textbf{Component} & \textbf{Value} \\
\midrule
Trainable parameters & 1.49B, excluding the frozen text encoder and the autoencoder \\
Encoder & 30 layers, width 1536, 24 query and 12 key-value heads, 0.78B parameters \\
Decoder & 16 layers, width 1536, 12 heads, long skip connections, 0.45B parameters \\
MLP & expansion $4\times$, SiLU \\
Cross-frame attention & frame-causal, window of 64 latent frames plus 4 pinned frames \\
Text encoder & Qwen3.5-4B (frozen), hidden states from 9 layers \\
Text connector & 4 layers, 64 thinking registers, 28 output registers \\
Tokens per latent frame & 512 (480 spatial, 28 text, 4 control) \\
Output resolution & $720 \times 1280$ \\
Latent frame & $15 \times 32 \times 128$, covering 4 perceptual frames \\
Control rate & one control vector per perceptual frame \\
Positional encoding & 2D GGRoPE (space) and 1D RoPE (time) \\
Noise conditioning & AdaLN with a shared projection and per-layer biases \\
\bottomrule
\end{tabular}
\end{table}

%======================================================================
\section{Training}
\label{sec:training}

\begin{figure}
    \centering
    \begin{tikzpicture}[wpFig]
  % Stage X centers across ~13.7cm (fits 5.5in textwidth cleanly)
  \def\sOne{1.32}
  \def\sTwo{4.52}
  \def\sThree{8.22}
  \def\sFour{11.92}

  % Vertical hairline dividers between stages
  \draw[draw=wpInk!18, densely dashed, line width=0.45pt] (2.68, -2.55) -- (2.68, 1.35);
  \draw[draw=wpInk!18, densely dashed, line width=0.45pt] (6.36, -2.55) -- (6.36, 1.35);
  \draw[draw=wpInk!18, densely dashed, line width=0.45pt] (10.06, -2.55) -- (10.06, 1.35);

  % =========================================================================
  % STAGE I: TEXT-TO-IMAGE (Decoder only, 1 latent frame)
  % =========================================================================
  \node[lbl, font=\sffamily\scriptsize] at (\sOne, 1.18) {\textbf{STAGE I}};
  \node[lbl, font=\sffamily\footnotesize] at (\sOne, 0.90) {text-to-image};

  \node[flatBox, draw=wpMuted, text=wpMuted, minimum width=1.82cm, minimum height=0.42cm,
    font=\sffamily\scriptsize] at (\sOne, 0.24) {no encoder layers};
  \wpPrism{\sOne}{-0.48}{1.82}{0.44}{0.14}{0.10}{dec}{1}
  \node[lbl, font=\sffamily\scriptsize] at (\sOne + 0.07, -0.53) {decoder};

  % Single 1x1 latent square
  \filldraw[fill=encF!75!white, draw=encL, line width=0.42pt, rounded corners=0.7pt]
    ({\sOne - 0.11}, -1.56) rectangle ({\sOne + 0.11}, -1.34);
  \node[sub, anchor=north] at (\sOne, -2.18) {\textbf{1 latent frame}};

  % =========================================================================
  % STAGE II: BIDIRECTIONAL VIDEO (Encoder + Decoder, full matrix)
  % =========================================================================
  \node[lbl, font=\sffamily\scriptsize] at (\sTwo, 1.18) {\textbf{STAGE II}};
  \node[lbl, font=\sffamily\footnotesize] at (\sTwo, 0.90) {bidirectional video};

  \wpPrism{\sTwo}{0.24}{1.82}{0.44}{0.14}{0.10}{enc}{1}
  \node[lbl, font=\sffamily\scriptsize] at (\sTwo + 0.07, 0.19) {encoder};
  \draw[wpFlow] (\sTwo + 0.07, -0.07) -- (\sTwo + 0.07, -0.20);
  \wpPrism{\sTwo}{-0.48}{1.82}{0.44}{0.14}{0.10}{dec}{1}
  \node[lbl, font=\sffamily\scriptsize] at (\sTwo + 0.07, -0.53) {decoder};

  % 6x6 bidirectional attention grid (all attended)
  \begin{scope}[shift={(\sTwo, -1.52)}]
    \foreach \r in {0,...,5}{%
      \foreach \c in {0,...,5}{%
        \filldraw[fill=encF!78!white, draw=encL!75, line width=0.32pt, rounded corners=0.5pt]
          ({-0.54 + \c*0.18}, {0.45 - \r*0.18}) rectangle ++(0.15, 0.15);
      }%
    }%
  \end{scope}
  \node[sub, anchor=north] at (\sTwo, -2.18) {\textbf{$8 \to 64$ latents}};

  % =========================================================================
  % STAGE III: CAUSAL VIDEO (Encoder + Decoder, lower-triangular causal mask)
  % =========================================================================
  \node[lbl, font=\sffamily\scriptsize] at (\sThree, 1.18) {\textbf{STAGE III}};
  \node[lbl, font=\sffamily\footnotesize] at (\sThree, 0.90) {causal video};

  \wpPrism{\sThree}{0.24}{1.82}{0.44}{0.14}{0.10}{enc}{1}
  \node[lbl, font=\sffamily\scriptsize] at (\sThree + 0.07, 0.19) {encoder};
  \draw[wpFlow] (\sThree + 0.07, -0.07) -- (\sThree + 0.07, -0.20);
  \wpPrism{\sThree}{-0.48}{1.82}{0.44}{0.14}{0.10}{dec}{1}
  \node[lbl, font=\sffamily\scriptsize] at (\sThree + 0.07, -0.53) {decoder};

  % 6x6 causal attention grid (c <= r attended, c > r masked)
  \begin{scope}[shift={(\sThree, -1.52)}]
    \foreach \r in {0,...,5}{%
      \foreach \c in {0,...,5}{%
        \ifnum\c>\r
          \filldraw[fill=latT!55!white, draw=latL!45, line width=0.32pt, rounded corners=0.5pt]
            ({-0.54 + \c*0.18}, {0.45 - \r*0.18}) rectangle ++(0.15, 0.15);
        \else
          \filldraw[fill=encF!78!white, draw=encL!75, line width=0.32pt, rounded corners=0.5pt]
            ({-0.54 + \c*0.18}, {0.45 - \r*0.18}) rectangle ++(0.15, 0.15);
        \fi
      }%
    }%
  \end{scope}
  \node[sub, anchor=north] at (\sThree, -2.18) {\textbf{$8 \to 64$ latents}};

  % =========================================================================
  % STAGE IV: LONG CONTEXT (Rolling window + pinned latents)
  % =========================================================================
  \node[lbl, font=\sffamily\scriptsize] at (\sFour, 1.18) {\textbf{STAGE IV}};
  \node[lbl, font=\sffamily\footnotesize] at (\sFour, 0.90) {long context};

  \wpPrism{\sFour}{0.24}{1.82}{0.44}{0.14}{0.10}{enc}{1}
  \node[lbl, font=\sffamily\scriptsize] at (\sFour + 0.07, 0.19) {encoder};
  \draw[wpFlow] (\sFour + 0.07, -0.07) -- (\sFour + 0.07, -0.20);
  \wpPrism{\sFour}{-0.48}{1.82}{0.44}{0.14}{0.10}{dec}{1}
  \node[lbl, font=\sffamily\scriptsize] at (\sFour + 0.07, -0.53) {decoder};

  % 6x6 long-context grid: col 0 pinned (sage), rolling window on recent causal cols, masked outside
  \begin{scope}[shift={(\sFour, -1.52)}]
    \foreach \r in {0,...,5}{%
      \foreach \c in {0,...,5}{%
        \ifnum\c=0
          \filldraw[fill=cndF!82!white, draw=cndL!80, line width=0.32pt, rounded corners=0.5pt]
            ({-0.54 + \c*0.18}, {0.45 - \r*0.18}) rectangle ++(0.15, 0.15);
        \else
          \pgfmathtruncatemacro{\dist}{\r - \c}%
          \ifnum\c>\r
            \filldraw[fill=latT!55!white, draw=latL!45, line width=0.32pt, rounded corners=0.5pt]
              ({-0.54 + \c*0.18}, {0.45 - \r*0.18}) rectangle ++(0.15, 0.15);
          \else\ifnum\dist>2
            \filldraw[fill=latT!55!white, draw=latL!45, line width=0.32pt, rounded corners=0.5pt]
              ({-0.54 + \c*0.18}, {0.45 - \r*0.18}) rectangle ++(0.15, 0.15);
          \else
            \filldraw[fill=encF!78!white, draw=encL!75, line width=0.32pt, rounded corners=0.5pt]
              ({-0.54 + \c*0.18}, {0.45 - \r*0.18}) rectangle ++(0.15, 0.15);
          \fi\fi
        \fi
      }%
    }%
  \end{scope}
  \node[sub, anchor=north] at (\sFour, -2.18) {\textbf{$144 \to 256$ latents}};

  % ---------------- Stage Transition Arrows (Between Stage Headers)
  \draw[wpFlow] ({\sOne + 0.96}, 1.04) -- ({\sTwo - 1.24}, 1.04);
  \draw[wpFlow] ({\sTwo + 1.02}, 1.04) -- ({\sThree - 1.02}, 1.04);
  \draw[wpFlow] ({\sThree + 1.02}, 1.04) -- ({\sFour - 1.02}, 1.04);

  % ---------------- Bottom Inline Key (Zero Outer Box)
  \filldraw[fill=encF!78!white, draw=encL!75, line width=0.32pt, rounded corners=0.5pt]
    (3.35, -2.74) rectangle ++(0.15, 0.15);
  \node[sub, anchor=west] at (3.56, -2.665) {latent attended};

  \filldraw[fill=cndF!82!white, draw=cndL!80, line width=0.32pt, rounded corners=0.5pt]
    (6.15, -2.74) rectangle ++(0.15, 0.15);
  \node[sub, anchor=west] at (6.36, -2.665) {pinned latent};

  \filldraw[fill=latT!55!white, draw=latL!45, line width=0.32pt, rounded corners=0.5pt]
    (8.85, -2.74) rectangle ++(0.15, 0.15);
  \node[sub, anchor=west] at (9.06, -2.665) {masked};
\end{tikzpicture}
    \caption[Training curriculum]{\textbf{Training curriculum.} The decoder is first trained alone on images, and the encoder is added in Stage II. Grids show which latents each latent can attend to, with rows for the latent being generated and columns for the latents it sees. Attention across latents moves from bidirectional to causal, and the last stage trains with a rolling window and pinned latents.}
    \label{fig:curriculum}
\end{figure}
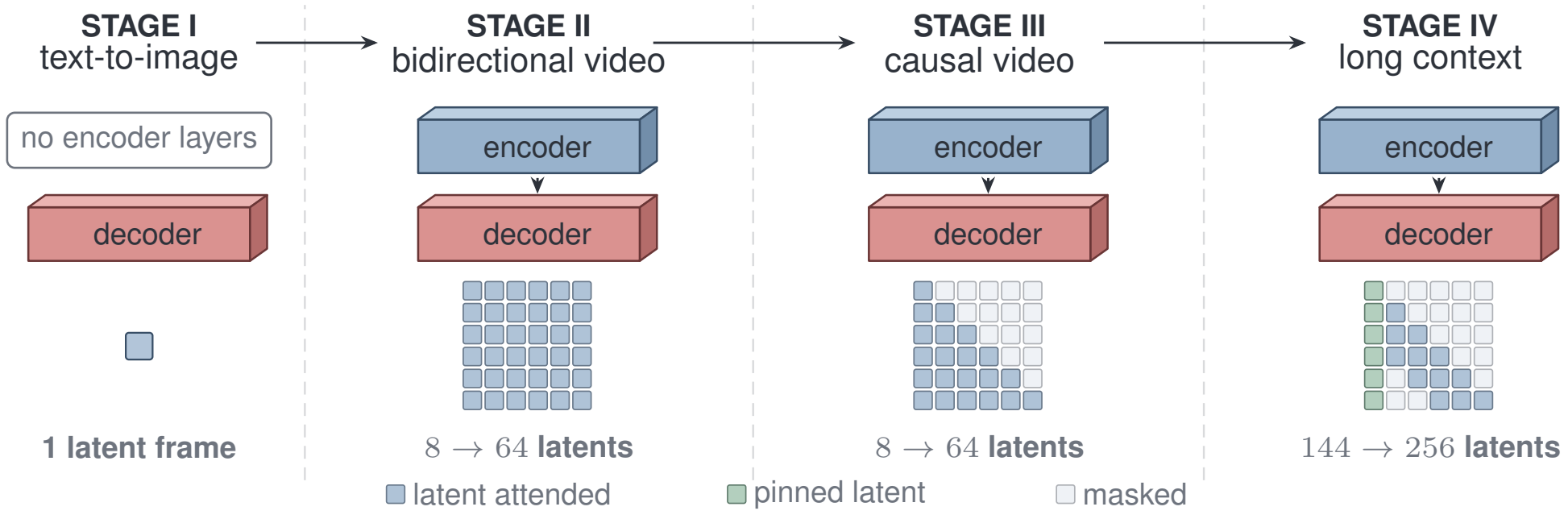

Waypoint-2 training is divided into four stages, including text-to-image pretraining,
bidirectional video pretraining, causal video adaptation, and long-context
finetuning. An overview of the training pipeline is provided in
Figure~\ref{fig:curriculum}.
In all four stages, the model is trained via the flow matching objective defined
in Equation~\eqref{eq:fm} and optimized using NorMuon~\cite{li2025normuonmakingmuonefficient}
for most matrix parameters and AdamW for zero- and one-dimensional parameters,
embeddings, and input/output projections.

\paragraph{Stage I: Text-to-Image Decoder Pretraining}
In the first stage, the SCD diffusion decoder and text-conditioning module are
pretrained on paired text and image data.
The encoder is left uninitialized and does not provide an input to the decoder.
Instead, the decoder receives as input
a learnable BOS embedding and effectively parameterizes a text-to-image (T2I) DiT.
This stage induces some baseline capability for image denoising in the
diffusion decoder, as well as general knowledge for text and visual correspondences.
To improve training efficiency, we use the self-distillation loss from
Chefer et al.\ \cite{chefer2026self}, which aligns intermediate decoder features
with features from an exponential-moving-average (EMA) teacher evaluated on a
less noisy version of the input.

\paragraph{Stage II: Bidirectional Video Pretraining}

Similar to prior works that distill bidirectional video diffusion models to
causal generators \cite{yin2025slow}, we proceed with a stage of text-to-video
training with bidirectional attention in the encoder.
We instantiate the encoder with zero-initialized AdaLN gates and output
projection weights, such that no information passes between frames. At this
point, each frame of a generated video is essentially generated independently.

Training proceeds  with the standard flow matching loss on videos.
Encoder inputs are noised, with all frames in a clip sharing the same
noise level, except for a prefix of at most two clean seed frames.
The length of the training videos is gradually increased over the course of
this stage.
To emulate the same input structure used for later causal fine-tuning stages,
encoder inputs are shifted forward by one timestep; in other words, tokens for
frame $t - 1$, passed as input to the encoder, are mapped to context embeddings
the decoder uses to generate frame $t$.
Dropout for text and control conditioning is applied independently,
enabling guidance to be applied separately for the two conditioning signals.

\paragraph{Stage III: Causal Adaptation}
We adapt the bidirectional video diffusion model into a causal generator by
training with teacher forcing, with a frame-causal attention mask in the
encoder.
Since a single forward pass with the decoder is cheap compared to the encoder,
we amortize encoder compute by re-using its context embeddings across multiple
independent draws for the decoder's input noise.
As in Stage II, the length of the training clips is gradually increased over
this stage. Unlike the preceding stages, the self-flow auxiliary loss is disabled starting from Stage III.

\paragraph{Stage IV: Long Context with Pinned Frames}
The last pretraining stage trains with the cache layout desired during
inference. Older frames leave a rolling window, while the BOS slot and the first
few frames stay pinned and remain visible to every later frame for the purpose
of avoiding temporal drift. The temporal positions assigned to the pinned frames
are remapped so that their positional distance from the current frame remains
within the context window. Sequences grow to 256 latent frames, about 17 seconds
of video.

\paragraph{Distillation}
Finally, we distill the causal model into a student that generates each frame in
four denoising steps, using a custom scheme built on recent few-step
distillation methods. The student is first trained with a MeanFlow
\cite{geng2026mean} loss, while distilling classifier-free guidance
(CFG) for text and controls into its predictions so that inference
requires only a single forward pass per step. We then refine the student
by training with on-policy autoregressive rollouts, as in Self-Forcing
\cite{huang2026self}, using distribution matching distillation
\cite{yin2024improved} against a frozen causal teacher and a trainable critic.
Similar to Solaris \cite{savva2026solarisbuildingmultiplayervideo}, we sample
each rollout without gradients and then re-process it in parallel with gradients
enabled, improving training throughput.
%======================================================================
\FloatBarrier
\section{Experiments}
\label{sec:experiments}

\begin{figure}[!htbp]
    \centering
    \includegraphics[width=\linewidth]{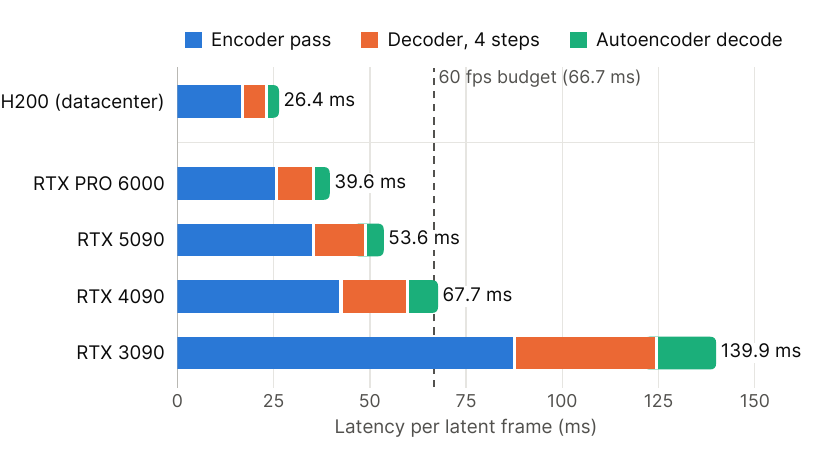}
    \caption[Latency breakdown across model components]{\textbf{Latency
    breakdown across model components.} Latency per latent frame on consumer
    GPUs and, for reference, a datacenter H200, including the encoder pass,
    four denoising steps, and autoencoder decoding. The dashed line marks the
    66.7\,ms budget for 60 RGB frames per second.}\label{fig:cost}
\end{figure}

\paragraph{Performance}
In Table~\ref{tab:fps}, we report the inference-time throughput of Waypoint-2 across
GPUs, with Waypoint-1.5 results provided as a reference. A breakdown of the
latency of generating one latent frame is provided in Figure~\ref{fig:cost}.

\begin{table}[!htbp]
\centering
\caption[Throughput across consumer GPUs]{Throughput across consumer GPUs, in
frames per second. Generation-only throughput for both models is measured in
BF16, starting from an empty cache and excluding decoding. Waypoint-1.5 results
are taken from \cite{rajpal2026waypoint15realtimevideoworld}. The final column
reports Waypoint-2 throughput including autoencoder decoding, measured with a
full context window.}\label{tab:fps}
\small
\vspace{0.1cm}
\setlength{\tabcolsep}{4pt}
\begin{tabular*}{\linewidth}{@{\extracolsep{\fill}}lrrr@{}}
\toprule
 & \multicolumn{2}{c}{\textbf{Generation only} (FPS)} & \multicolumn{1}{c}{\textbf{With decoding} (FPS)} \\
\cmidrule(lr){2-3}\cmidrule(lr){4-4}
\textbf{Hardware} & \textbf{Waypoint-1.5} & \textbf{Waypoint-2 (720p)} & \textbf{Waypoint-2 (720p)} \\
\midrule
RTX PRO 6000 Blackwell & 87.76 & 123.42 & 101.04 \\
RTX 5090 & 66.28 & 89.80 & 74.62 \\
RTX 4090 & 66.60 & 71.67 & 59.08 \\
RTX 3090 & 21.60 & 35.12 & 28.58 \\
RTX 3070 & 14.45 & 20.50 & 16.87 \\
RTX 3060 & 8.80 & 14.28 & 11.72 \\
\midrule
H200 (datacenter, for reference) & 168.86 & 234.80 & 151.53 \\
\bottomrule
\end{tabular*}
\end{table}

\begin{figure}[H]
    \centering
    \includegraphics[width=\linewidth]{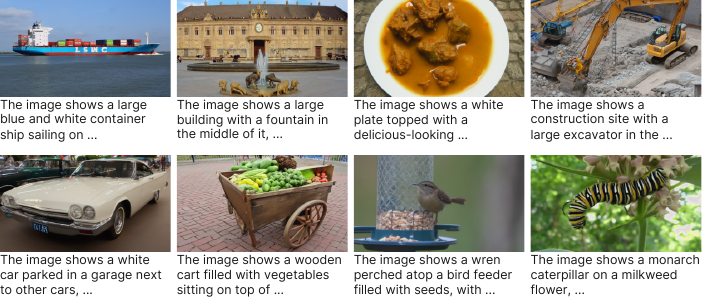}
    \caption[Stage I samples]{\textbf{Stage I samples.} T2I samples from the
    decoder after Stage I, at 720p with 50 steps and a guidance scale of 5.
    Prompts are captions of held-out images, shortened here.}
    \label{fig:t2i}
\end{figure}

\begin{figure}[!tbp]
    \centering
    %% Time since the first frame, and the direction of time
    \makebox[0.192\textwidth]{\small 0\,s}\hspace{1pt}%
    \makebox[0.192\textwidth]{\small 7.5\,s}\hspace{1pt}%
    \makebox[0.192\textwidth]{\small 15\,s}\hspace{1pt}%
    \makebox[0.192\textwidth]{\small 22.5\,s}\hspace{1pt}%
    \makebox[0.192\textwidth]{\small 30\,s}%
    \\[-1pt]
    \makebox[\dimexpr 0.96\textwidth + 4pt\relax]{\rightarrowfill}%
    \\[2pt]
    %% Rollout 1
    \includegraphics[width=0.192\textwidth]{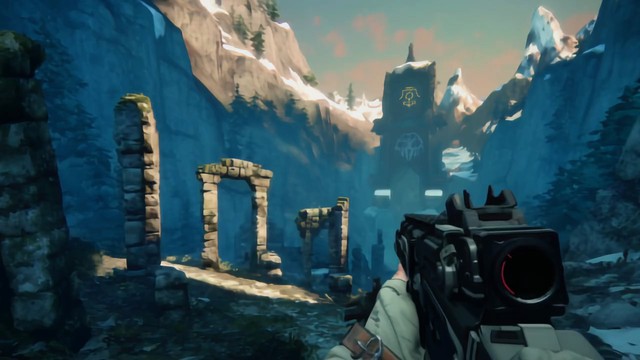}\hspace{1pt}%
    \includegraphics[width=0.192\textwidth]{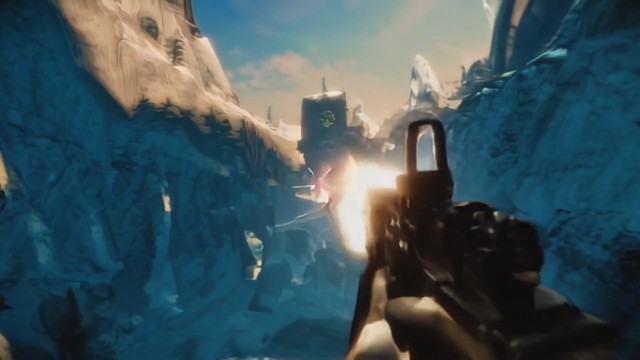}\hspace{1pt}%
    \includegraphics[width=0.192\textwidth]{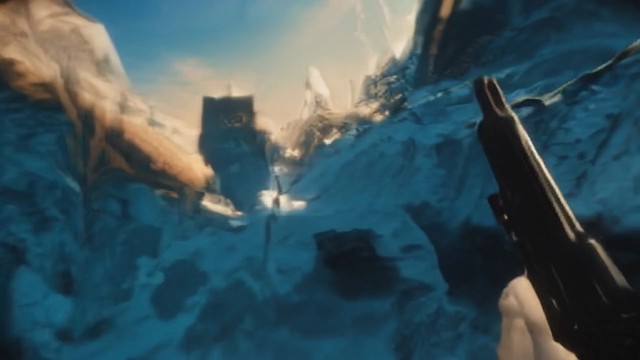}\hspace{1pt}%
    \includegraphics[width=0.192\textwidth]{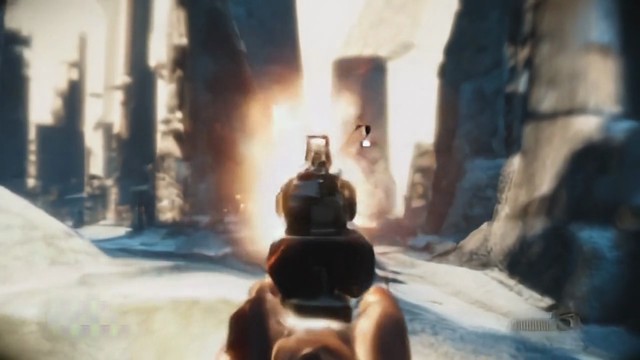}\hspace{1pt}%
    \includegraphics[width=0.192\textwidth]{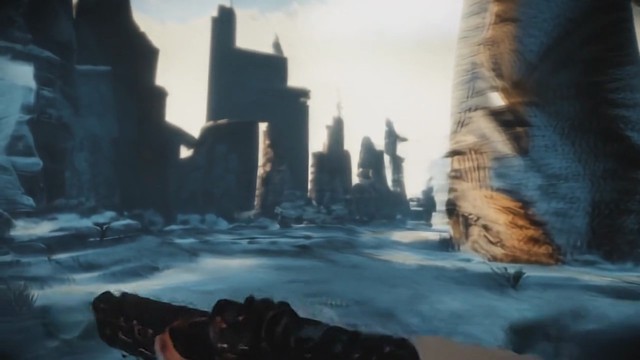}%
    \\[3pt]
    %% Rollout 2
    \includegraphics[width=0.192\textwidth]{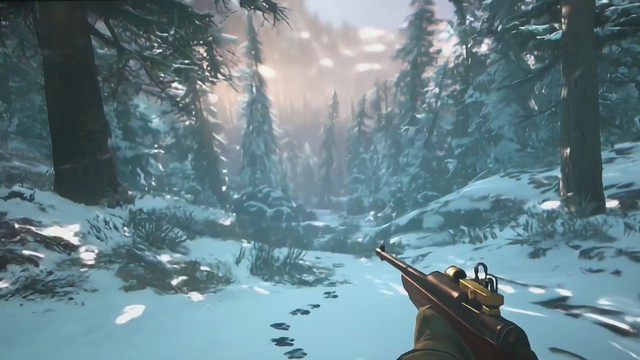}\hspace{1pt}%
    \includegraphics[width=0.192\textwidth]{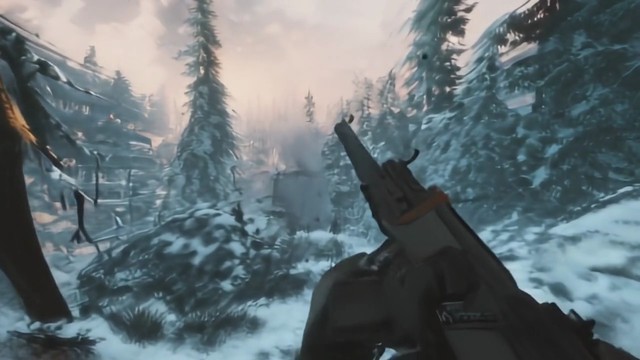}\hspace{1pt}%
    \includegraphics[width=0.192\textwidth]{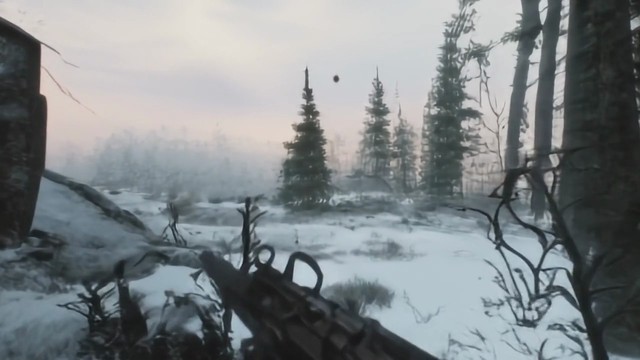}\hspace{1pt}%
    \includegraphics[width=0.192\textwidth]{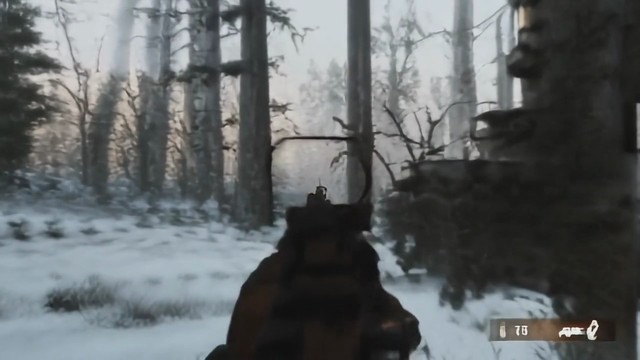}\hspace{1pt}%
    \includegraphics[width=0.192\textwidth]{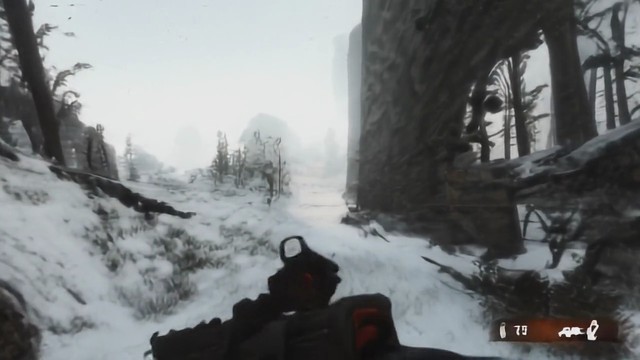}%
    \\[3pt]
    %% Rollout 3
    \includegraphics[width=0.192\textwidth]{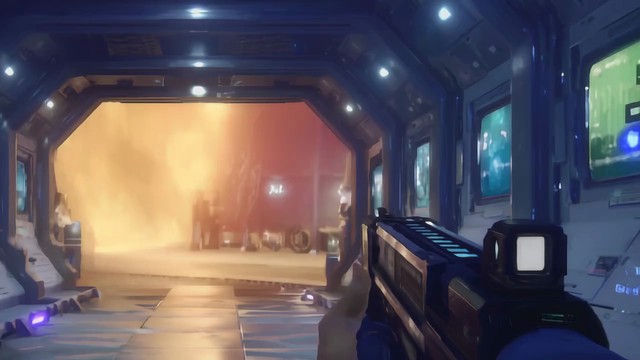}\hspace{1pt}%
    \includegraphics[width=0.192\textwidth]{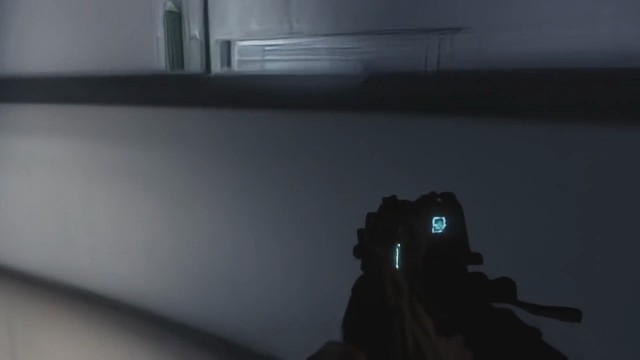}\hspace{1pt}%
    \includegraphics[width=0.192\textwidth]{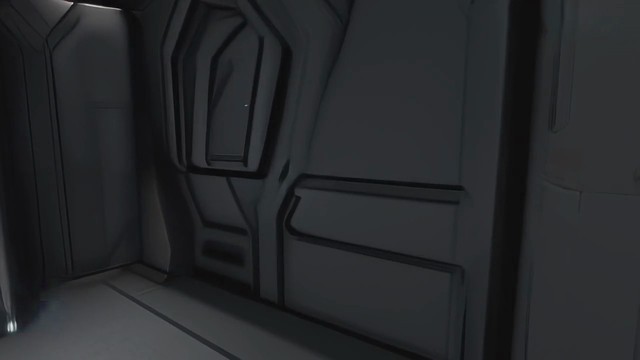}\hspace{1pt}%
    \includegraphics[width=0.192\textwidth]{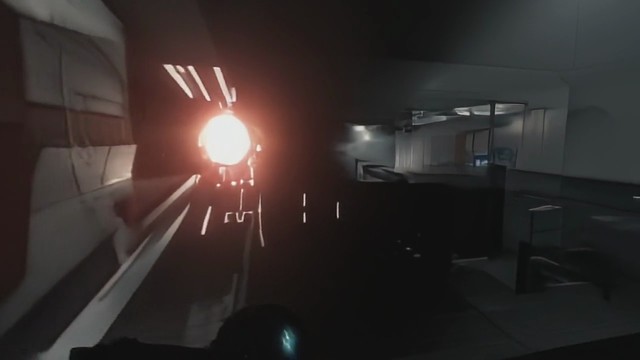}\hspace{1pt}%
    \includegraphics[width=0.192\textwidth]{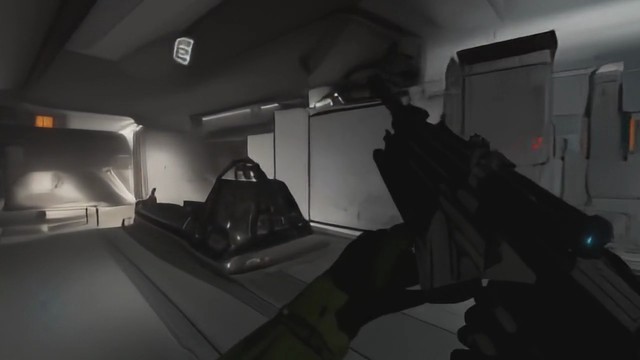}%
    \\[3pt]
    %% Rollout 4
    \includegraphics[width=0.192\textwidth]{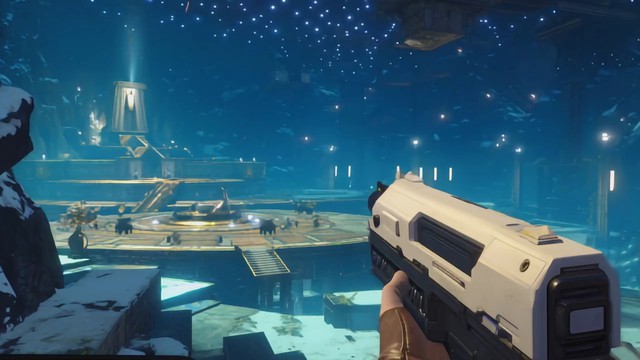}\hspace{1pt}%
    \includegraphics[width=0.192\textwidth]{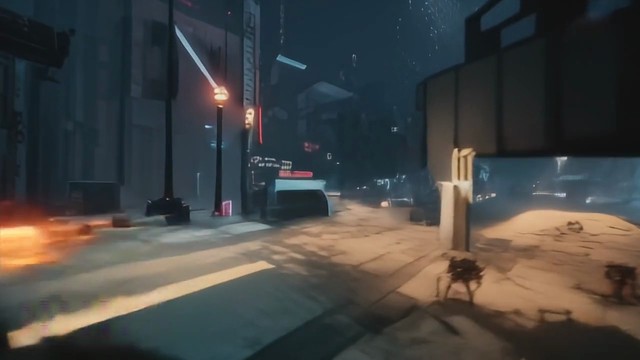}\hspace{1pt}%
    \includegraphics[width=0.192\textwidth]{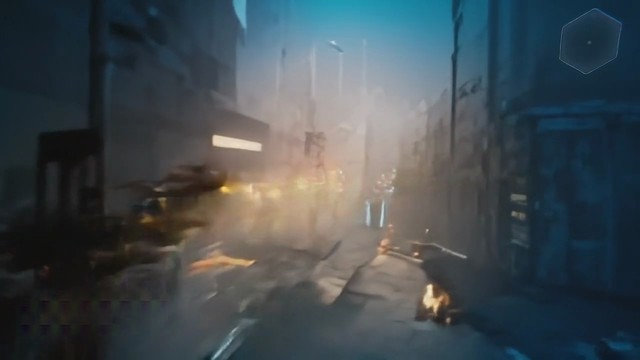}\hspace{1pt}%
    \includegraphics[width=0.192\textwidth]{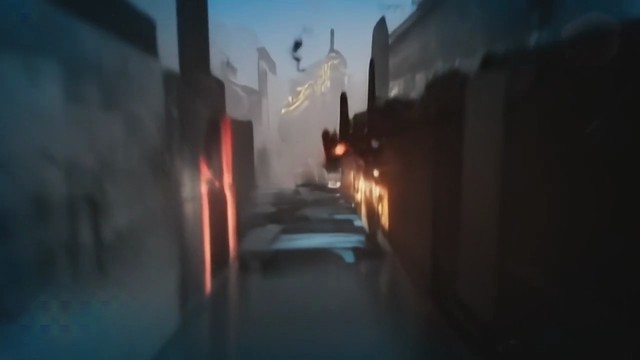}\hspace{1pt}%
    \includegraphics[width=0.192\textwidth]{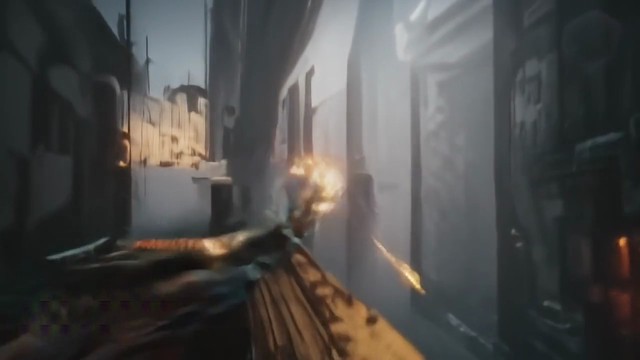}%
    \\[3pt]
    %% Rollout 5
    \includegraphics[width=0.192\textwidth]{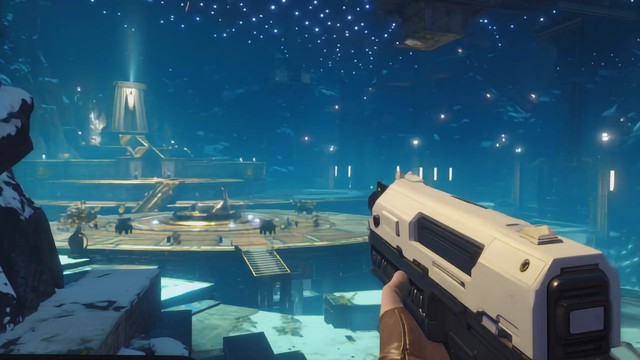}\hspace{1pt}%
    \includegraphics[width=0.192\textwidth]{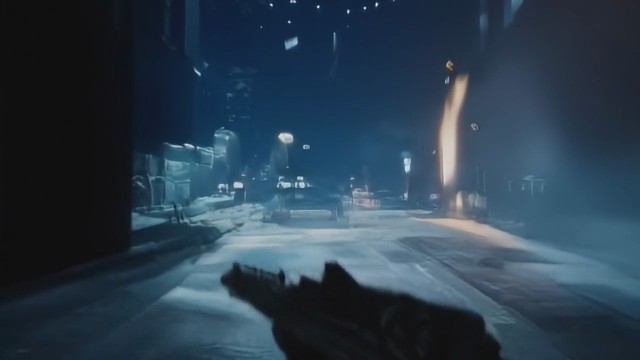}\hspace{1pt}%
    \includegraphics[width=0.192\textwidth]{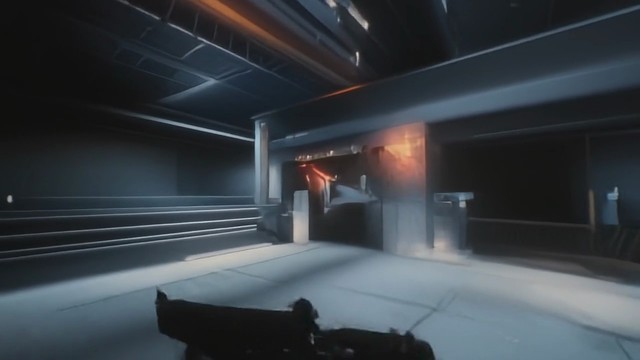}\hspace{1pt}%
    \includegraphics[width=0.192\textwidth]{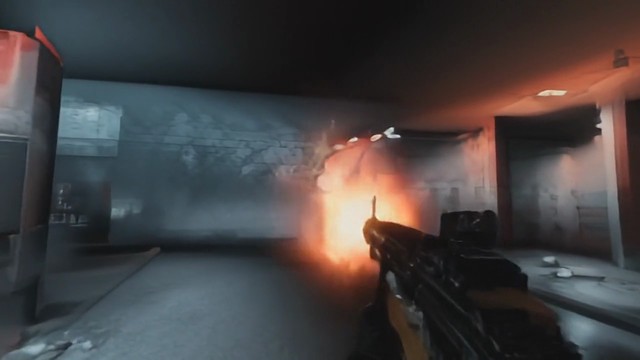}\hspace{1pt}%
    \includegraphics[width=0.192\textwidth]{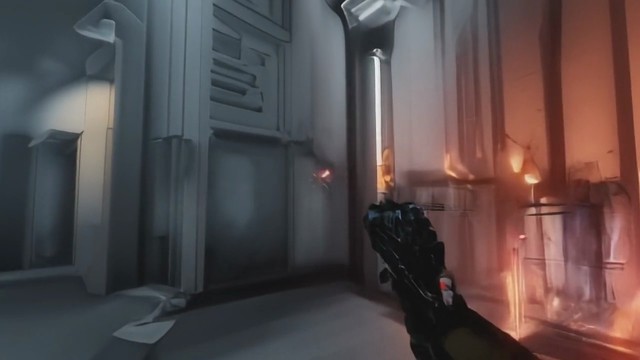}%
    \caption[Waypoint-2 rollouts]{\textbf{Waypoint-2 autoregressive rollouts.} Each row is a 30-second rollout.}
    \label{fig:rollouts}
\end{figure}

\paragraph{Generation Quality}
\begin{table}[!htbp]
\small
\begin{minipage}[c]{0.44\linewidth}
\caption[Text-to-image quality]{Stage I T2I quality on 10,000 held-out prompts. 50 Euler steps, CFG scale 5, no schedule shift.}
\label{tab:t2i}
\end{minipage}\hfill
\begin{minipage}[c]{0.52\linewidth}
\centering
\setlength{\tabcolsep}{4pt}
\begin{tabular}{lrr}
\toprule
\textbf{Model} & \textbf{FID} $\downarrow$ & \textbf{SigLIP 2} $\uparrow$ \\
\midrule
Real images, autoencoded & 1.49 & 7.51 \\
Stage I decoder & 10.29 & 8.55 \\
\bottomrule
\end{tabular}
\end{minipage}
\end{table}
Table~\ref{tab:t2i} and Figure~\ref{fig:t2i} show text-to-image quality after Stage I. The decoder reaches an FID of 10.3 compared to 1.5 for real images passed through the autoencoder. This reconstruction baseline provides a lower bound on the FID achievable by a generator operating in this latent space. The generated samples also achieve a higher SigLIP 2 score than the real images (8.55 versus 7.51), indicating stronger text–image alignment under this metric. We generate the samples using classifier-free guidance (CFG) with a scale of 5. This setting favors prompt adherence over sample diversity and can increase FID. Table~\ref{tab:video} reports video quality by training stage and conditioning mode, and Figure~\ref{fig:rollouts} shows qualitative rollouts.

\begin{table}[H]
\centering
\caption[Video quality]{Video quality on 256 held-out two-second gameplay clips, as KDD \cite{stein2023exposing} / JEDi \cite{luo2025beyond} (lower is better).}
\label{tab:video}
\small
\resizebox{\linewidth}{!}{%
\begin{tabular}{lcccc}
\toprule
\textbf{Model} & \textbf{Text and controls} & \textbf{Text only} & \textbf{Controls only} & \textbf{Seedless} \\
\midrule
End of Stage II (bidirectional) & 0.39 / 0.09 & 1.12 / 0.55 & 0.48 / 0.10 & 1.07 / 0.19 \\
End of Stage III (causal) & 1.43 / 0.18 & 1.18 / 0.44 & 1.46 / 0.18 & 1.47 / 0.21 \\
End of Stage IV (long context) & 1.67 / 0.22 & 1.76 / 0.43 & 1.62 / 0.21 & 1.66 / 0.26 \\
Distilled model & 0.45 / 0.09 & 0.97 / 0.34 & 0.53 / 0.09 & 1.50 / 0.24 \\
\midrule
Waypoint-1.5 \cite{rajpal2026waypoint15realtimevideoworld}, inference engine & n/a & n/a & 0.66 / 0.22 & n/a \\
Waypoint-2, inference engine & 0.67 / 0.10 & 0.65/0.51 & 0.65 / 0.09 & 0.72 / 0.16 \\
\bottomrule
\end{tabular}}
\end{table}

\paragraph{Control Fidelity}
We evaluate control fidelity using two video-based models. An inverse dynamics
model (IDM) predicts keyboard and mouse actions for each frame. Depth Anything 3
\cite{lin2025depth} estimates camera rotation. The metrics are computed for 104
held-out four-second windows in which the player moves and turns. Each world
model is seeded with the real first frame and driven by the recorded input.
Waypoint-2 is the only text-conditioned model and also receives the caption.
Waypoint-2 achieves control-fidelity scores comparable to those measured on real
gameplay. The IDM predicts the held keys and mouse-motion direction from
Waypoint-2’s generated video at least as accurately as it does from real
footage. Estimated camera rotation also tracks mouse motion closely, with a
rotation-agreement score of 0.87, compared with 0.88 for real video.
Waypoint-1.5 adheres to the recorded mouse motion less accurately, exhibiting
more than twice the directional error and lower rotation agreement.

\begin{table}[!htbp]
\centering
\caption[Control fidelity]{Control fidelity on held-out four-second windows.
Key F1 compares IDM's WASD predictions with input keys. Mouse direction error is
median angle between predicted and input mouse motion. Rotation agreement is
median correlation between yaw from DA3 and mouse motion.}
\label{tab:control}
\small
\begin{tabular}{lccc}
\toprule
\textbf{Model} & \textbf{Key F1} $\uparrow$ & \textbf{Mouse direction error} $\downarrow$ & \textbf{Rotation agreement} $\uparrow$ \\
\midrule
Real video (reference) & 0.86 & 2.0$^\circ$ & 0.88 \\
\midrule
Waypoint-1.5 \cite{rajpal2026waypoint15realtimevideoworld} & 0.88 & 4.3$^\circ$ & 0.64 \\
Waypoint-2 & \textbf{0.91} & \textbf{1.8$^\circ$} & \textbf{0.87} \\
\bottomrule
\end{tabular}
\end{table}

\begin{figure}[!htbp]
    \centering
    \includegraphics[width=\linewidth]{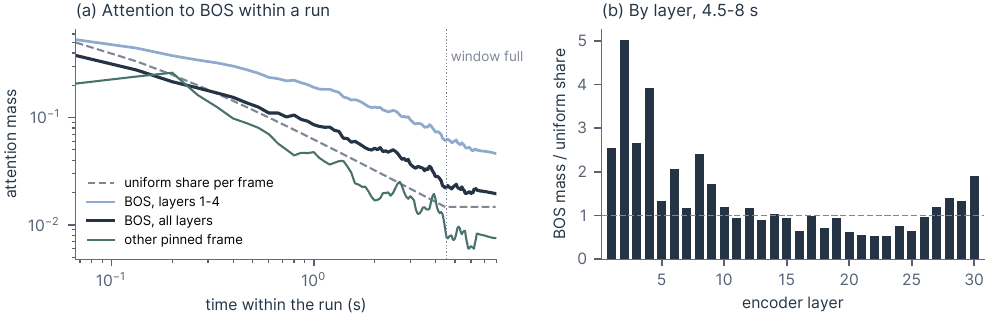}
    \caption[BOS token]{\textbf{BOS token.} (a) Attention that the encoder
    places on BOS and on other pinned frames within a run, averaged over eight
    rollouts, with share each frame would receive under uniform attention. (b)
    BOS attention by encoder layer once the window is full, relative to uniform
    share.}
    \label{fig:bos}
\end{figure}

We study how the encoder uses BOS in text-conditional rollouts of the distilled model
without seed frames, using captions of held-out clips and scripted input
(Figure~\ref{fig:distilled_t2i}, walking forward while turning). Every later
frame keeps attending to BOS (Figure~\ref{fig:bos}a). Once the window is full,
BOS receives 1.4 times as much attention as an average cached frame. Each of the
other three pinned frames receives approximately half as much attention as BOS.
Most of this attention comes from the first four encoder layers, which give BOS
3.5 times the average share (Figure~\ref{fig:bos}b). A few heads that resemble
the attention sinks of language models \cite{xiao2024efficient} also contribute.
One of them places about half of its attention on BOS.

%======================================================================
\section{Conclusion}
\label{sec:conclusion}
We presented Waypoint-2, a real-time video world model built on SCD. Encoding
the context once per frame and denoising with a shallow decoder allows most of
the model’s parameters to reside in the encoder, which runs only once per frame.
The factorization also supports decoder pretraining on text-to-image data.
Waypoint-2 generates 720p video from text,
keyboard and mouse input at 75 FPS on an RTX 5090, including decoding. Its
control-fidelity metrics are comparable to those measured on real gameplay.
After distillation into a four-step model, its video quality approaches that of
the bidirectional Stage II model. Future work includes extending memory beyond
the current attention window, supporting longer rollouts, quantizing the model
for smaller GPUs, and incorporating additional input devices.

\bibliographystyle{plainnat}
\bibliography{neurips_2026}

\begin{thebibliography}{44}
\providecommand{\natexlab}[1]{#1}
\providecommand{\url}[1]{\texttt{#1}}
\expandafter\ifx\csname urlstyle\endcsname\relax
  \providecommand{\doi}[1]{doi: #1}\else
  \providecommand{\doi}{doi: \begingroup \urlstyle{rm}\Url}\fi

\bibitem[Agarwal et~al.(2026)Agarwal, Meshram, Singh, Suman, Lapp, Matiana,
  Castricato, and Frazier]{agarwal2026combat}
Anmol Agarwal, Pranay Meshram, Sumer Singh, Saurav Suman, Andrew Lapp,
  Shahbuland Matiana, Louis Castricato, and Spencer Frazier.
\newblock Combat: Conditional world models for behavioral agent training.
\newblock \emph{arXiv preprint arXiv:2603.00825}, 2026.

\bibitem[{AlayaWorld Team}(2026)]{team2026alayaworld}
{AlayaWorld Team}.
\newblock Alayaworld: Long-horizon and playable video world generation.
\newblock \emph{arXiv preprint arXiv:2607.06291}, 2026.

\bibitem[Alonso et~al.(2024)Alonso, Jelley, Micheli, Kanervisto, Storkey,
  Pearce, and Fleuret]{alonso2024diffusion}
Eloi Alonso, Adam Jelley, Vincent Micheli, Anssi Kanervisto, Amos Storkey, Tim
  Pearce, and Fran{\c{c}}ois Fleuret.
\newblock Diffusion for world modeling: Visual details matter in atari.
\newblock \emph{Advances in Neural Information Processing Systems}, 37, 2024.

\bibitem[Bai et~al.(2026)Bai, He, Li, Shechtman, Huang, and
  Wu]{bai2026causality}
Xingjian Bai, Guande He, Zhengqi Li, Eli Shechtman, Xun Huang, and Zongze Wu.
\newblock Causality in video diffusers is separable from denoising.
\newblock In \emph{Conference on Computer Vision and Pattern Recognition 2026},
  2026.

\bibitem[Boer~Bohan(2025)]{BoerBohan2025TAEHV}
Ollin Boer~Bohan.
\newblock {TAEHV: Tiny AutoEncoder for Hunyuan Video}.
\newblock \url{https://github.com/madebyollin/taehv}, 2025.
\newblock Accessed: 2026-06-10.

\bibitem[Brooks et~al.(2024)Brooks, Peebles, Holmes, DePue, Guo, Jing, Schnurr,
  Taylor, Luhman, Luhman, Ng, Wang, and Ramesh]{videoworldsimulators2024}
Tim Brooks, Bill Peebles, Connor Holmes, Will DePue, Yufei Guo, Li~Jing, David
  Schnurr, Joe Taylor, Troy Luhman, Eric Luhman, Clarence Ng, Ricky Wang, and
  Aditya Ramesh.
\newblock Video generation models as world simulators.
\newblock 2024.
\newblock URL
  \url{https://openai.com/research/video-generation-models-as-world-simulators}.

\bibitem[Chefer et~al.(2026)Chefer, Esser, Lorenz, Podell, Raja, Tong,
  Torralba, and Rombach]{chefer2026self}
Hila Chefer, Patrick Esser, Dominik Lorenz, Dustin Podell, Vikash Raja, Vinh
  Tong, Antonio Torralba, and Robin Rombach.
\newblock Self-supervised flow matching for scalable multi-modal synthesis.
\newblock \emph{arXiv preprint arXiv:2603.06507}, 2026.

\bibitem[Crowson et~al.(2024)Crowson, Baumann, Birch, Abraham, Kaplan, and
  Shippole]{crowson2024scalable}
Katherine Crowson, Stefan~Andreas Baumann, Alex Birch, Tanishq~Mathew Abraham,
  Daniel~Z Kaplan, and Enrico Shippole.
\newblock Scalable high-resolution pixel-space image synthesis with hourglass
  diffusion transformers.
\newblock \emph{arXiv preprint arXiv:2401.11605}, 2024.

\bibitem[Cui et~al.(2026)Cui, Wu, Li, Yang, Li, Wang, Bai, Ban, and
  Hsieh]{cui2026selfforcing}
Justin Cui, Jie Wu, Ming Li, Tao Yang, Xiaojie Li, Rui Wang, Andrew Bai,
  Yuanhao Ban, and Cho-Jui Hsieh.
\newblock Self-forcing++: Towards minute-scale high-quality video generation.
\newblock In \emph{The Fourteenth International Conference on Learning
  Representations}, 2026.

\bibitem[{Decart}(2024)]{decart2024oasis}
{Decart}.
\newblock Oasis: A universe in a transformer, 2024.
\newblock URL \url{https://oasis-model.github.io/}.

\bibitem[{DreamX Team}(2026)]{dreamxworld2026}
{DreamX Team}.
\newblock Dreamx-world 1.0: A general-purpose interactive world model.
\newblock \emph{arXiv preprint arXiv:2606.16993}, 2026.

\bibitem[Geng et~al.(2025)Geng, Deng, Bai, Kolter, and He]{geng2026mean}
Zhengyang Geng, Mingyang Deng, Xingjian Bai, Zico Kolter, and Kaiming He.
\newblock Mean flows for one-step generative modeling.
\newblock \emph{Advances in Neural Information Processing Systems}, 38, 2025.

\bibitem[{Google DeepMind}(2025)]{genie3}
{Google DeepMind}.
\newblock Genie 3: A new frontier for world models.
\newblock 2025.
\newblock URL
  \url{https://deepmind.google/discover/blog/genie-3-a-new-frontier-for-world-models/}.

\bibitem[Ha and Schmidhuber(2018)]{ha2018world}
David Ha and J{\"u}rgen Schmidhuber.
\newblock World models.
\newblock \emph{arXiv preprint arXiv:1803.10122}, 2018.

\bibitem[HaCohen et~al.(2024)HaCohen, Chiprut, Brazowski, Shalem, Moshe,
  Richardson, Levin, Shiran, Zabari, Gordon, et~al.]{hacohen2024ltx}
Yoav HaCohen, Nisan Chiprut, Benny Brazowski, Daniel Shalem, Dudu Moshe, Eitan
  Richardson, Eran Levin, Guy Shiran, Nir Zabari, Ori Gordon, et~al.
\newblock Ltx-video: Realtime video latent diffusion.
\newblock \emph{arXiv preprint arXiv:2501.00103}, 2024.

\bibitem[Huang et~al.(2025)Huang, Li, He, Zhou, and Shechtman]{huang2026self}
Xun Huang, Zhengqi Li, Guande He, Mingyuan Zhou, and Eli Shechtman.
\newblock Self forcing: Bridging the train-test gap in autoregressive video
  diffusion.
\newblock \emph{Advances in Neural Information Processing Systems}, 38, 2025.

\bibitem[{Kairos Team}(2026)]{kairos2026}
{Kairos Team}.
\newblock Kairos: A regret-aware native world-action model stack for physical
  ai.
\newblock \emph{arXiv preprint arXiv:2606.16533}, 2026.

\bibitem[Li et~al.(2025{\natexlab{a}})Li, Tang, Xu, Wu, Zhou, Shao, Yu, Cao,
  and Lu]{li2025hunyuangamecraft}
Jiaqi Li, Junshu Tang, Zhiyong Xu, Longhuang Wu, Yuan Zhou, Shuai Shao, Tianbao
  Yu, Zhiguo Cao, and Qinglin Lu.
\newblock Hunyuan-gamecraft: High-dynamic interactive game video generation
  with hybrid history condition.
\newblock \emph{arXiv preprint arXiv:2506.17201}, 2025{\natexlab{a}}.

\bibitem[Li et~al.(2025{\natexlab{b}})Li, Liu, Liang, Chen, and
  Zhao]{li2025normuonmakingmuonefficient}
Zichong Li, Liming Liu, Chen Liang, Weizhu Chen, and Tuo Zhao.
\newblock Normuon: Making muon more efficient and scalable.
\newblock \emph{arXiv preprint arXiv:2510.05491}, 2025{\natexlab{b}}.

\bibitem[Lin et~al.(2025)Lin, Chen, Liew, Chen, Li, Shi, Feng, and
  Kang]{lin2025depth}
Haotong Lin, Sili Chen, Junhao Liew, Donny~Y Chen, Zhenyu Li, Guang Shi, Jiashi
  Feng, and Bingyi Kang.
\newblock Depth anything 3: Recovering the visual space from any views.
\newblock \emph{arXiv preprint arXiv:2511.10647}, 2025.

\bibitem[Lipman et~al.(2022)Lipman, Chen, Ben-Hamu, Nickel, and
  Le]{lipman2022flow}
Yaron Lipman, Ricky~TQ Chen, Heli Ben-Hamu, Maximilian Nickel, and Matt Le.
\newblock Flow matching for generative modeling.
\newblock \emph{arXiv preprint arXiv:2210.02747}, 2022.

\bibitem[Luo et~al.(2025)Luo, Favero, Luo, Jolicoeur-Martineau, and
  Pal]{luo2025beyond}
Ge~Ya Luo, Gian~Mario Favero, Zhi~Hao Luo, Alexia Jolicoeur-Martineau, and
  Christopher Pal.
\newblock Beyond {FVD}: Enhanced evaluation metrics for video generation
  quality.
\newblock In \emph{International Conference on Learning Representations}, 2025.

\bibitem[Mao et~al.(2026)Mao, Li, Li, Xu, Ying, and Zhang]{mao2026yume1}
Xiaofeng Mao, Zhen Li, Chuanhao Li, Xiaojie Xu, Kaining Ying, and Kaipeng
  Zhang.
\newblock Yume1.5: A text-controlled interactive world generation model.
\newblock In \emph{Proceedings of the IEEE/CVF Conference on Computer Vision
  and Pattern Recognition}, 2026.

\bibitem[NVIDIA(2026)]{cosmos3_2026}
NVIDIA.
\newblock Cosmos 3: Omnimodal world models for physical ai.
\newblock \emph{arXiv preprint arXiv:2606.02800}, 2026.

\bibitem[Oquab et~al.(2023)Oquab, Darcet, Moutakanni, Vo, Szafraniec, Khalidov,
  Fernandez, Haziza, Massa, El-Nouby, et~al.]{oquab2023dinov2}
Maxime Oquab, Timoth{\'e}e Darcet, Th{\'e}o Moutakanni, Huy Vo, Marc
  Szafraniec, Vasil Khalidov, Pierre Fernandez, Daniel Haziza, Francisco Massa,
  Alaaeldin El-Nouby, et~al.
\newblock Dinov2: Learning robust visual features without supervision.
\newblock \emph{arXiv preprint arXiv:2304.07193}, 2023.

\bibitem[Qian et~al.(2026)Qian, Wang, Zhang, Zou, Yu, Li, Liu, Li, Kang, Huang,
  et~al.]{qian2026matrix}
Runjia Qian, Zile Wang, Jihai Zhang, Kai Zou, Wei Yu, Jiaxing Li, Zexiang Liu,
  Yaokun Li, Fei Kang, Kaichen Huang, et~al.
\newblock Matrix-game 3.5: Enhancing real-time streaming interactive world
  models with patch memory.
\newblock \emph{arXiv preprint arXiv:2608.29910}, 2026.

\bibitem[Rajpal(2026)]{rajpal2026decouplingappearancegeometrydiffusion}
Rajit Rajpal.
\newblock Decoupling appearance and geometry in diffusion world models.
\newblock \emph{arXiv preprint arXiv:2610.20625}, 2026.

\bibitem[Rajpal et~al.(2026)Rajpal, Matiana, Pyn, Agarwal, Craig, Lapp, Hunsur,
  BuGhanem, Fox, Sanders, Poole, Park, Rossi, Frazier, and
  Castricato]{rajpal2026waypoint15realtimevideoworld}
Rajit Rajpal, Shahbuland Matiana, Liew~Wei Pyn, Anmol Agarwal, Ryan Craig,
  Andrew Lapp, Mithun Hunsur, Sami BuGhanem, Scottie Fox, Aaron Sanders, Carson
  Poole, Irene Park, Dave Rossi, Spencer Frazier, and Louis Castricato.
\newblock Waypoint-1.5: A real-time video world model for consumer hardware.
\newblock \emph{arXiv preprint arXiv:2609.37107}, 2026.

\bibitem[{Robbyant Team}(2026)]{robbyantteam2026advancingopensourceworldmodels}
{Robbyant Team}.
\newblock Advancing open-source world models.
\newblock \emph{arXiv preprint arXiv:2601.20540}, 2026.

\bibitem[Savva et~al.(2026)Savva, Michel, Lu, Waiwitlikhit, Meehan, Mishra,
  Poddar, Lu, and Xie]{savva2026solarisbuildingmultiplayervideo}
Georgy Savva, Oscar Michel, Daohan Lu, Suppakit Waiwitlikhit, Timothy Meehan,
  Dhairya Mishra, Srivats Poddar, Jack Lu, and Saining Xie.
\newblock Solaris: Building a multiplayer video world model in minecraft.
\newblock \emph{arXiv preprint arXiv:2602.22208}, 2026.

\bibitem[Stein et~al.(2023)Stein, Cresswell, Hosseinzadeh, Sui, Ross,
  Villecroze, Liu, Caterini, Taylor, and Loaiza-Ganem]{stein2023exposing}
George Stein, Jesse Cresswell, Rasa Hosseinzadeh, Yi~Sui, Brendan Ross,
  Valentin Villecroze, Zhaoyan Liu, Anthony~L Caterini, Eric Taylor, and
  Gabriel Loaiza-Ganem.
\newblock Exposing flaws of generative model evaluation metrics and their
  unfair treatment of diffusion models.
\newblock \emph{Advances in Neural Information Processing Systems}, 36, 2023.

\bibitem[Sun et~al.(2025)Sun, Zhang, Wang, Wu, Wang, Wang, Wang, Zhang, Wang,
  and Guo]{sun2025worldplay}
Wenqiang Sun, Haiyu Zhang, Haoyuan Wang, Junta Wu, Zehan Wang, Zhenwei Wang,
  Yunhong Wang, Jun Zhang, Tengfei Wang, and Chunchao Guo.
\newblock Worldplay: Towards long-term geometric consistency for real-time
  interactive world modeling.
\newblock \emph{arXiv preprint arXiv:2512.14614}, 2025.

\bibitem[{Team HunyuanWorld}(2025)]{hyworld2025}
{Team HunyuanWorld}.
\newblock Hy-world 1.5: A systematic framework for interactive world modeling
  with real-time latency and geometric consistency.
\newblock Technical report, 2025.
\newblock URL
  \url{https://3d-models.hunyuan.tencent.com/world/world1_5/HYWorld_1.5_Tech_Report.pdf}.

\bibitem[Unterthiner et~al.(2018)Unterthiner, Van~Steenkiste, Kurach, Marinier,
  Michalski, and Gelly]{unterthiner2018towards}
Thomas Unterthiner, Sjoerd Van~Steenkiste, Karol Kurach, Raphael Marinier,
  Marcin Michalski, and Sylvain Gelly.
\newblock Towards accurate generative models of video: A new metric \&
  challenges.
\newblock \emph{arXiv preprint arXiv:1812.01717}, 2018.

\bibitem[Valevski et~al.(2025)Valevski, Leviathan, Arar, and
  Fruchter]{valevski2025diffusion}
Dani Valevski, Yaniv Leviathan, Moab Arar, and Shlomi Fruchter.
\newblock Diffusion models are real-time game engines.
\newblock In \emph{International Conference on Learning Representations}, 2025.

\bibitem[Wan et~al.(2025)Wan, Wang, Ai, Wen, Mao, Xie, Chen, Yu, Zhao, Yang,
  et~al.]{wan2025wan}
Team Wan, Ang Wang, Baole Ai, Bin Wen, Chaojie Mao, Chen-Wei Xie, Di~Chen,
  Feiwu Yu, Haiming Zhao, Jianxiao Yang, et~al.
\newblock Wan: Open and advanced large-scale video generative models.
\newblock \emph{arXiv preprint arXiv:2503.20314}, 2025.

\bibitem[Wang et~al.(2026)Wang, Liu, Li, Huang, Xu, Kang, An, Wang, Jiang, Wei,
  et~al.]{wang2026matrix}
Zile Wang, Zexiang Liu, Jiaxing Li, Kaichen Huang, Baixin Xu, Fei Kang, Mengyin
  An, Peiyu Wang, Biao Jiang, Yichen Wei, et~al.
\newblock Matrix-game 3.0: Real-time and streaming interactive world model with
  long-horizon memory.
\newblock \emph{arXiv preprint arXiv:2604.08995}, 2026.

\bibitem[Xiao et~al.(2024)Xiao, Tian, Chen, Han, and Lewis]{xiao2024efficient}
Guangxuan Xiao, Yuandong Tian, Beidi Chen, Song Han, and Mike Lewis.
\newblock Efficient streaming language models with attention sinks.
\newblock In \emph{International Conference on Learning Representations}, 2024.

\bibitem[Xu et~al.(2026)Xu, Jiang, Shu, Sunkavalli, Patel, and
  Mei]{xu2026wonder}
Jiacong Xu, Hanwen Jiang, Zhixin Shu, Kalyan Sunkavalli, Vishal~M Patel, and
  Yiqun Mei.
\newblock Wonder: Video world model done better.
\newblock \emph{arXiv preprint arXiv:2607.26037}, 2026.

\bibitem[Yang et~al.(2025)Yang, Huang, Chu, Xiao, Zhao, Wang, Li, Xie, Chen,
  Lu, et~al.]{yang2025longlive}
Shuai Yang, Wei Huang, Ruihang Chu, Yicheng Xiao, Yuyang Zhao, Xianbang Wang,
  Muyang Li, Enze Xie, Yingcong Chen, Yao Lu, et~al.
\newblock Longlive: Real-time interactive long video generation.
\newblock \emph{arXiv preprint arXiv:2509.22622}, 2025.

\bibitem[Yin et~al.(2024)Yin, Gharbi, Park, Zhang, Shechtman, Durand, and
  Freeman]{yin2024improved}
Tianwei Yin, Micha{\"e}l Gharbi, Taesung Park, Richard Zhang, Eli Shechtman,
  Fredo Durand, and William~T Freeman.
\newblock Improved distribution matching distillation for fast image synthesis.
\newblock \emph{Advances in neural information processing systems}, 37, 2024.

\bibitem[Yin et~al.(2025)Yin, Zhang, Zhang, Freeman, Durand, Shechtman, and
  Huang]{yin2025slow}
Tianwei Yin, Qiang Zhang, Richard Zhang, William~T Freeman, Fredo Durand, Eli
  Shechtman, and Xun Huang.
\newblock From slow bidirectional to fast autoregressive video diffusion
  models.
\newblock In \emph{2025 IEEE/CVF Conference on Computer Vision and Pattern
  Recognition (CVPR)}. IEEE, 2025.

\bibitem[Zhou et~al.(2025)Zhou, Wu, Jiang, Obeid, and Lan]{zhou2025value}
Zhanchao Zhou, Tianyi Wu, Zhiyun Jiang, Fares Obeid, and Zhenzhong Lan.
\newblock Value residual learning.
\newblock In \emph{Proceedings of the 63rd Annual Meeting of the Association
  for Computational Linguistics (Volume 1: Long Papers)}, 2025.

\bibitem[Zhu et~al.(2026)Zhu, Liu, Zhao, Ye, Chen, Yu, He, Han, and
  Xie]{zhu2026sanawm}
Haoyi Zhu, Haozhe Liu, Yuyang Zhao, Tian Ye, Junsong Chen, Jincheng Yu, Tong
  He, Song Han, and Enze Xie.
\newblock Sana-wm: Efficient minute-scale world modeling with hybrid linear
  diffusion transformer.
\newblock \emph{arXiv preprint arXiv:2605.15178}, 2026.

\end{thebibliography}

%======================================================================
\appendix

\section{Training Hyperparameters}
\label{app:hparams}
All stages use NorMuon (learning rate $10^{-3}$, momentum 0.95, weight decay 0.01) for 2D weight matrices and AdamW (learning rate $10^{-4}$, $\beta = (0.9, 0.95)$, weight decay 0.01) for the remaining parameters, with noise levels drawn as in Section~\ref{sec:problem}.

\begin{table}[H]
\centering
\caption[Training hyperparameters by stage]{Training hyperparameters by stage.
Clip and window lengths are in latent frames. The global batch is the number of
sequences per optimizer step. In Stage I, a sequence is a pack of up to 64
images. Steps are optimizer steps. Stage III starts from the Stage II (short)
model.}
\label{tab:hparams}
\small
\resizebox{\linewidth}{!}{%
\begin{tabular}{lcccccc}
\toprule
& \textbf{I} & \textbf{II (short)} & \textbf{II (long)} & \textbf{III (short)} & \textbf{III (long)} & \textbf{IV} \\
\midrule
Attention across frames & -- & bidirectional & bidirectional & causal & causal & causal \\
Window & -- & 8 & 64 & 8 & 64 & 64, plus 4 pinned \\
Clip length & 1 & 8 & 64 & 8 & 64 & 144 to 256 \\
Global batch & 64 & 64 & 64 & 16 & 32 & 32 \\
Decoder draws $K$ & 1 & 1 & 1 & 4 & 4 & 1 \\
Self-Flow token ratio & 0.2 & 0.1 & 0.1 & off & off & off \\
Clean seed frames & -- & up to 2 & up to 2 & -- & -- & -- \\
Text dropout & 0.1 & 0.1 & 0.1 & 0.1 & 0.1 & 0.1 \\
Control dropout & -- & 0.1 & 0.5 & 0.1 & 0.1 & 0.1 \\
Steps & 350k & 425k & 50k & 25k & 50k & 50k \\
\bottomrule
\end{tabular}}
\end{table}

\section{Autoencoder Reconstructions}\label{app:ae_samples}
\begin{figure}[!htbp]
    \centering
    \includegraphics[width=\linewidth]{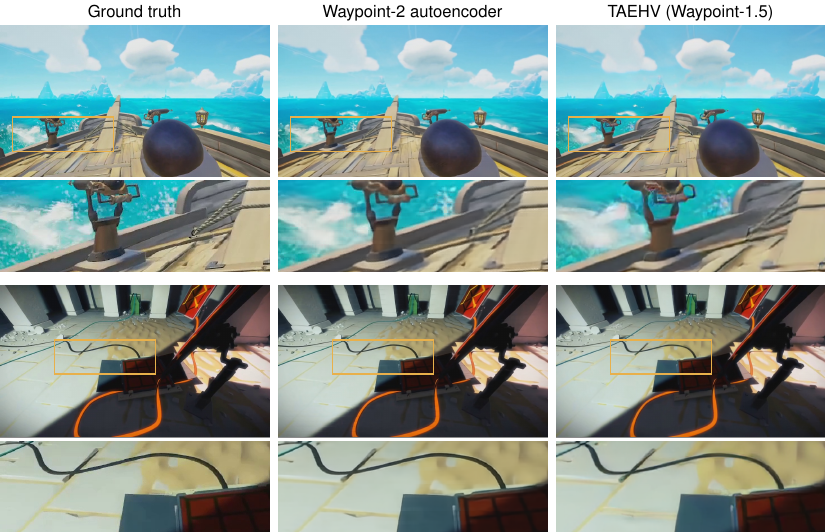}
    \caption[Autoencoder reconstructions]{\textbf{Autoencoder reconstructions.} Held-out frames (left), reconstructions by the Waypoint-2 autoencoder (middle) and by TAEHV, the autoencoder of Waypoint-1.5 (right). Boxes mark the zoomed crops.}
    \label{fig:ae_samples}
\end{figure}

Figure~\ref{fig:ae_samples} shows held-out frames reconstructed by the Waypoint-2 autoencoder and by TAEHV, the autoencoder of Waypoint-1.5.

\section{Additional Samples}
\label{app:samples}
\begin{figure}[H]
    \centering
    \includegraphics[width=\linewidth]{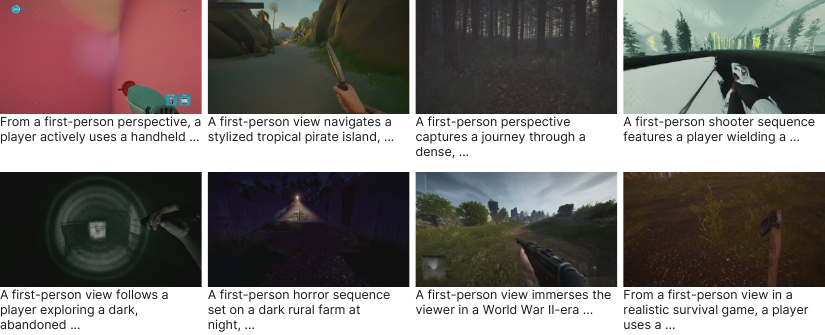}
    \caption[Text-to-image samples from the distilled model]{\textbf{Text-to-image samples from the distilled model.} First frames generated from text prompts without seed images using four denoising steps at 720p.}
    \label{fig:distilled_t2i}
\end{figure}

Figure~\ref{fig:distilled_t2i} shows the first frames generated by the distilled model from text prompts, without seed images. Each rollout begins with the BOS token.

\end{document}